\documentclass{article}
\usepackage{iclr2027_conference,times}
\usepackage[T1]{fontenc}
\usepackage{amsmath,amssymb,amsthm,booktabs,graphicx,array,multirow}
\usepackage{caption,enumitem,microtype,xcolor,url,flafter,float}
\usepackage[hyperfootnotes=false,colorlinks=true,linkcolor=black,citecolor=black,urlcolor=blue!45!black]{hyperref}
\usepackage{tabularx}
\newtheorem{proposition}{Proposition}

\newcommand{\FID}{\operatorname{FID}}

\iclrfinalcopy
\hypersetup{pdftitle={Better Positions or Different Values? Rethinking Confidence Ranking in Guided Masked Image Generation}}

\title{Better Positions or Different Values?\\Rethinking Confidence Ranking in\\Guided Masked Image Generation}
\author{Xiaosheng He$^{1}$\quad Feng-Lin Liu$^{2}$\quad Lin Gao$^{2}$\quad Yu-Kun Lai$^{3}$\\
\textbf{Huangying Zhan$^{4}$\quad Shin-Fang Chng$^{4}$\quad Yi Xu$^{5}$\quad Guosheng Lin$^{1,*}$}\\[3pt]
{\small $^{1}$Nanyang Technological University}\\
{\small $^{2}$Institute of Computing Technology, Chinese Academy of Sciences}\\
{\small $^{3}$Cardiff University\quad $^{4}$Goertek Alpha Labs\quad $^{5}$Goertek}\\
{\small $^{*}$Corresponding author}}
\hypersetup{pdfauthor={Xiaosheng He, Feng-Lin Liu, Lin Gao, Yu-Kun Lai, Huangying Zhan, Shin-Fang Chng, Yi Xu, Guosheng Lin}}

\begin{document}
\raggedbottom
\newcommand{\ElamADten}{8.18\ [7.34,9.24]}
\newcommand{\ElamADfour}{0.23\ [-0.48,0.94]}

\maketitle
\lhead{Preprint}
\begingroup
\renewcommand{\thefootnote}{}
\footnotetext{Code is available at \mbox{\url{https://github.com/marxwhat-bit/positions-or-values}}.}
\endgroup
\begin{abstract}
Confidence ranking in masked image generation favors positions whose sampled
tokens have high model probabilities, and its advantage over random positions
depends on the sampling temperature. \citet{demystifying} showed how ranking
induces implicit cooling in a single sampling step.
Under assumptions about complete image generation, we turn this local effect
into a temperature rule for text-to-image models with classifier-free guidance.
We develop the rule on one model and test it on three more.
As predicted, ranking helps above the best tested temperature for random
positions but offers little advantage at that temperature.
On MMaDA-8B, ranking at a fixed strength improves Fr\'echet Inception Distance
(FID) by 16.4 at temperature 1.4 but worsens it by 6.1 at 1.0.
After separate temperature tuning, the one-sided 95\% upper limit on ranking's
FID gain is below 2 in each of 12 held-out comparisons at standard step counts.
We extend the single-step analysis to samplers that commit many positions at
once or use different probabilities to sample values and rank positions.
The resulting approximation predicts the distribution of committed values
more accurately and provides a starting point for tuning ranking strength.
At a shared temperature, drawing values from this distribution at random
positions recovers 95--104\% of ranking's FID gain in seven settings across five models.
We also show that changing position scores alone can weaken the guidance
reflected in committed values.
These findings call for temperature-calibrated baselines and guidance controls when
the scoring rule changes effective guidance.
\end{abstract}

\section{Introduction}
\label{sec:intro}

\begin{figure}[t]
\centering
\includegraphics[width=\linewidth]{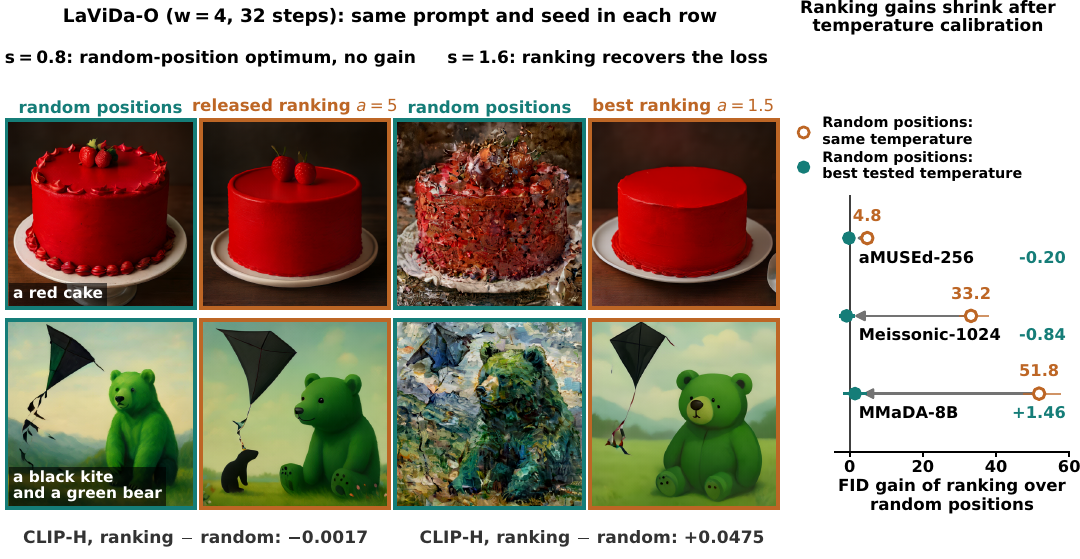}
\caption{\textbf{What confidence ranking gains depends on temperature.}
\emph{Left:} Each LaViDa-O row shares a prompt and seed. Smaller $a$ means stronger ranking.
Numbers are mean CLIP-H gains over random positions across 241 prompts.
Ranking helps at $s=1.6$ but gives little gain at $s=0.8$.
\emph{Right:} Each row fixes the ranking settings. Random positions use the same temperature
(open circles) or their best tested temperature (filled dots). The two points use separate
evaluations for aMUSEd and Meissonic. Both MMaDA points use 700 development prompts
(Table~\ref{tab:collapse-full}). Table~\ref{tab:collapse} reports held-out gains.}
\label{fig:lavida-teaser}
\end{figure}

Masked image generators draw a candidate token at each masked position from the model's predicted distribution, or \emph{proposal}, and commit a subset of positions at each step \citep{maskgit,muse}.
Most released samplers prioritize positions whose sampled tokens have the highest model probabilities. This confidence ranking comes from MaskGIT and is used by aMUSEd, Meissonic and LaViDa-O \citep{amused,meissonic,lavidao}.
However, the advantage over random positions depends on temperature. On
MMaDA-8B \citep{mmada}, ranking at a fixed strength improves FID by 16.4 at
temperature 1.4 but worsens it by 6.1 at 1.0. LaViDa-O shows a similar
pattern in mean CLIP-H gains for image--text alignment (Figure~\ref{fig:lavida-teaser}).
Because ranking scores depend on the sampled candidates, selecting positions
also changes the distribution of committed values. A gain from ranking may therefore
come from better positions, different values or both.
How much of the gain remains after each sampler chooses its own temperature?~(Q1)
Can we predict how ranking changes committed values and use this prediction to
choose ranking strength?~(Q2) Can position scoring alter guidance toward the
prompt even when guidance for sampling values is fixed?~(Q3)

\citet{demystifying} show that confidence ranking favors high-probability
values and thus acts as implicit cooling. On an unconditional MAGE model
\citep{mage}, lowering the temperature for random positions recovers most of its
benefit. On class-conditional MaskGIT with classifier-free guidance (CFG),
they tie the temperature adjustment to the ranking noise. This leaves open how
the samplers compare when each can choose its own temperature. Moreover, their approximation
assumes that each step commits few positions and that sampling and ranking
use the same probabilities. Released samplers can violate both assumptions.

To test the cooling explanation in complete generation with CFG, we formulate a
\emph{temperature rule} under assumptions motivated by our aMUSEd observations.
The rule predicts that ranking helps only above the optimal temperature for
random positions, with weaker ranking preferred as temperature approaches
that optimum. On Meissonic, LaViDa-O and MMaDA-8B, we find a clear gain
at a higher temperature but no clear advantage at the best tested temperature
for random positions.
After separate temperature calibration on these models, aMUSEd and MaskGIT,
the estimated FID gain varies in sign. Its one-sided 95\% upper limit is
below 2 FID in each of 12 comparisons (Table~\ref{tab:collapse}).

To choose a ranking strength at a given temperature, we need to quantify the cooling it induces.
When a step commits many positions, high-confidence candidates are almost
certain to be selected. The sparse \emph{power form} of \citet{demystifying}
misses this saturation and can therefore overstate the concentration of
committed values. Our \emph{finite-gate law} accounts for saturation and for
distinct probabilities in value sampling and position scoring.
On aMUSEd at $g=4$, when a step commits half the remaining
positions, the finite gate reduces the mean total-variation error from 0.22
to about 0.006 (Section~\ref{sec:model}). In nine of ten sweeps, the strength
it recommends is within one grid step of the best tested strength, compared
with seven for the power form (Section~\ref{sec:law-strength}).

Drawing committed values from the finite-gate law at random positions,
with commit counts fixed, reproduces MMaDA's temperature-dependent reversal. At a shared temperature,
this value-only sampler recovers 95--104\% of ranking's FID gain across seven
settings on five models. Yet on LaViDa-O, ranking still improves FID when
both samplers use the same joint distribution of values given the selected
positions (Section~\ref{sec:law-controls}).

Beyond cooling, position scoring can also change \emph{effective guidance},
the strength of the prompt's influence on committed values.
Our \textsc{Cond} probe leaves candidate sampling unchanged but scores positions
using the conditional probabilities before CFG amplification.
Under the power form, it has the same effective temperature as confidence
ranking but lower guidance. Sparse-selection tests with double-precision CFG
support this relation (Section~\ref{sec:coefficient-check}).
We compare two aMUSEd samplers with random positions and identical
temperatures. Applying the predicted guidance schedule improves FID by 7.0
over keeping guidance fixed at $g=10$ (Section~\ref{sec:model-traj}).

In answering these questions, we make three contributions.
\begin{itemize}[leftmargin=*,nosep,beginpenalty=10000]
\item We test the temperature rule on four text-to-image models with CFG and
estimate how much of ranking's FID gain remains after calibration on these
models and a class-conditional MaskGIT.
\item We derive a finite-gate approximation that improves predictions of committed
values and helps choose ranking strength. Using it, we show that changing
values alone can recover nearly the entire gain even when position selection helps.
\item We derive the guidance change induced by conditional scoring and demonstrate
its effect on FID at matched temperatures.
\end{itemize}

Section~\ref{sec:model} addresses Q2 by modeling committed values. This analysis
motivates the temperature tests in Section~\ref{sec:law} (Q1) and the guidance
experiments in Section~\ref{sec:score-guidance} (Q3).

\section{Setup}
\label{sec:problem}\label{sec:comparisons}
We compare confidence ranking with random position selection, both at a shared
temperature and after each sampler chooses its own temperature.

\paragraph{Sampler.}
At each of $T$ steps, the current sequence of tokens and masks defines the
\emph{sampling state}. For each of the $m$ masked positions $i$, the model
predicts logits $z_{c,i}$ with the prompt and $z_{u,i}$ without it, both
conditioned on this state. At guidance $w$ and temperature $s$,
classifier-free guidance \citep{cfg} gives the candidate proposal
\begin{equation}
q_{w,s,i}=\operatorname{softmax}\bigl([(1+w)z_{c,i}-w\,z_{u,i}]/s\bigr).
\label{eq:proposal}
\end{equation}
Setting $w=0$ removes CFG amplification and gives the conditional distribution
$q_{0,s,i}$, which still uses the prompt. aMUSEd and Meissonic use $g=1+w$ as
their guidance parameter.
Standard confidence ranking, \textsc{Conf}, commits $k$ positions as follows.
\begin{enumerate}[leftmargin=2.4em,nosep]
\item[(S1)] Draw a candidate value $X_i\sim q_{w,s,i}$ at every masked position.
\item[(S2)] Score its position using the probability of that candidate value:
\begin{equation}
S_i=\log q_{w,s,i}(X_i)+\tau G_i,\qquad \tau=r\alpha_t,
\label{eq:score}
\end{equation}
where $G_i$ is standard Gumbel noise drawn independently at each position \citep{gumbel_topk}, and
$\alpha_t$ is the noise scale at step $t$ in the released schedule.
\item[(S3)] Commit the $k$ positions with the largest scores, retaining their candidate values.
\end{enumerate}

\paragraph{Temperature and ranking strength.}
Temperature $s$ controls the spread of the candidate proposal, while ranking
noise $\tau$ perturbs position scores. In (S1)--(S3), $\tau\to0$ gives greedy
confidence ranking, while $\tau\to\infty$ gives \emph{random positions}:
uniformly selected positions retaining the candidates from (S1).
The \emph{ranking strength} is $1/\tau$, so larger noise means weaker ranking.
The noise multiplier is $r$ for aMUSEd, Meissonic and MMaDA, and $a$ for LaViDa-O.
Releases differ in $\alpha_t$ and their scoring probabilities. LaViDa-O samples
values from $q_{w,s}$ but ranks positions with temperature-one probabilities $q_{w,1}$
(Table~\ref{tab:models} in Appendix~\ref{app:protocol}).

\paragraph{Two comparisons.}
A \emph{shared-temperature comparison} uses the same temperature for both
samplers, whereas a \emph{calibrated comparison} uses each sampler's best
tested temperature. We hold guidance and step count fixed in both cases.

\paragraph{Experimental settings.}
We evaluate aMUSEd, Meissonic, MMaDA and LaViDa-O on COCO captions \citep{coco}.
For LaViDa-O's temperature sweep and the compositional evaluations we use GenEval prompts.
For class-conditional generation we evaluate MaskGIT-PyTorch on ImageNet
\citep{maskgitpytorch,imagenet} (Appendix~\ref{app:maskgit}).
Runs follow the released re-masking policy unless stated otherwise.
After developing the temperature rule on aMUSEd-256, we specified the tests on
the other three text-to-image models before generating their test images
(Appendix~\ref{app:registration}).

\paragraph{Evaluation.}
Gains correspond to lower $\mathrm{FID}_n$ on $n$ generated images or higher
CLIP or GenEval scores. GenEval checks objects, counts, colors and spatial
relations. Unless stated otherwise, we report 95\% paired bootstrap intervals
over prompts and call a difference significant when its interval excludes zero.

\section{How confidence ranking changes committed values}
\label{sec:model}\label{sec:model-score}
At a fixed sampling state, let $\widetilde q_i$ denote the distribution of $X_i$
conditional on position $i$ being committed. For standard confidence scores,
the likelihood tilt of \citet{demystifying} gives
\begin{equation}
\widetilde q_i(x)=\frac{q_{w,s,i}(x)\,\pi_i\bigl(q_{w,s,i}(x)\bigr)}{Z_i}.
\label{eq:tilt}
\end{equation}
Here $\pi_i(\rho)$ is the probability of committing position $i$ given that
its candidate has probability $\rho$ under the proposal. Averaging over
candidates gives the inclusion probability $Z_i$.
For sparse commits and $\tau>0$, the \emph{power form} of \citet{demystifying}
approximates $\pi_i(\rho)$ by a function proportional to $\rho^{1/\tau}$, giving
\begin{equation}
q_i^{\rm pow}(x)\propto q_{w,s,i}(x)^{1+1/\tau},\qquad
s'=\frac{s\tau}{1+\tau}.
\label{eq:coords}
\end{equation}
Thus $q_i^{\rm pow}$ is the proposal $q_{w,s',i}$ at effective temperature
$s'<s$ and unchanged guidance $w$ (Appendix~\ref{app:model}).

\paragraph{A saturating approximation for denser commits.}

As generation progresses, a single step can commit a large fraction of the
remaining positions.
For example, aMUSEd-256 commits 3 of 256 masked positions at step 0 but 33 of
the remaining 66 at step 10 of 12. As the committed fraction grows, the commit
probabilities of high-confidence candidates approach one. The power form
misses this saturation.

To model saturation, write $q_i$ for the value proposal and $h_i$ for the
probabilities used to score positions.
For $1\leq k<m$ and $\tau>0$, a candidate is retained if its score exceeds the $k$th largest
score among the other $m-1$ positions. We approximate this random competing
threshold by one fixed value $\log\theta$ shared across the state.
This is most plausible when competing thresholds concentrate near a common value.
For scoring probability $\rho=h_i(x)$ and standard Gumbel noise $G$, the resulting
commit probability is
\[
f(\rho)=\Pr\!\left(\log \rho+\tau G>\log\theta\right)
    =1-\exp\!\left[-\left(\frac{\rho}{\theta}\right)^{1/\tau}\right].
\]
This fixed-threshold approximation is motivated by classical sampling without
replacement \citep{rosen1972,rosen2001order}. We combine this gate with the likelihood tilt to obtain the
\emph{finite-gate law}, with $\theta$ set to give $k$ commits in expectation:
\begin{equation}
\widehat q_i(x)=\frac{q_i(x)f(h_i(x))}{\widehat Z_i},\qquad
\widehat Z_i=\sum_xq_i(x)f(h_i(x)),\qquad \sum_{i=1}^{m}\widehat Z_i=k.
\label{eq:finite-gate-main}
\end{equation}
Here $\widehat Z_i$ approximates the inclusion probability $Z_i$ in Eq.~\eqref{eq:tilt}.
When $(\rho/\theta)^{1/\tau}$ is small, $f(\rho)\approx(\rho/\theta)^{1/\tau}$ and the gate
recovers the power form. As this quantity grows, $f(\rho)$ approaches one. If every
position is committed, the value distribution is simply $q_i$.

Unlike the power form with standard confidence scores, the finite-gate law need
not belong to the temperature--guidance family. Its effective temperature and
guidance at each state and position are the parameters of the closest proposal in
KL divergence, within the domain used in Appendix~\ref{app:projection}:
\[
(s'_i,w'_i)\in\operatorname*{arg\,min}_{s',\,w'}
\operatorname{KL}\!\left(\widehat q_i\,\Vert\,q_{w',s',i}\right).
\]
We compare both approximations with Monte Carlo estimates of the committed-value
distribution on 20 aMUSEd-256 states per step and guidance, with $s=1$, $r=6$
and $T=12$ (Appendix~\ref{app:threshold}).

Averaged over states and positions, both approximations have
total-variation error below 0.006 at steps 0 and 5. At step 10, the finite-gate error is about 0.006 at both guidance levels,
compared with 0.22 at $g=4$ and 0.17 at $g=10$ for the power form.

On MMaDA, the largest mean error of the finite gate is 0.0304, at the
released noise level with 33\% of positions committed. At this setting the
power-form error is 0.531 (Table~\ref{tab:rb-threshold}). Across individual positions,
the median finite-gate error is 0.014 and the maximum is 0.411
(Table~\ref{tab:gate-quadrature}).

The power form's tendency to overstate concentration also follows from an entropy
bound. For standard confidence scores, $h_i=q_i$, the entropy of a
committed value lies between the power-form and proposal entropies when candidates
are drawn independently (Proposition~\ref{prop:entropy} in Appendix~\ref{app:model}).

\paragraph{Different probabilities for values and positions.}
The distinction between $q_i$ and $h_i$ also matters for sparse commits.
LaViDa-O draws values from $q_{w,s}$ but scores positions with $q_{w,1}$
(Table~\ref{tab:models} in Appendix~\ref{app:protocol}).
The power form gives
\[
q_i^{\rm pow}(x)\propto q_{w,s,i}(x)\,q_{w,1,i}(x)^{1/\tau},\qquad
s'=\frac{s\tau}{s+\tau}.
\]
Guidance stays $w$, but the temperature relation differs from
Eq.~\eqref{eq:coords} unless $s=1$ (Appendix~\ref{app:model}).
Thus, implicit cooling depends on both the scoring probabilities and ranking noise.

\section{Temperature predictions and full-generation tests}
\label{sec:law}
The entropy bound supports a cooling interpretation even when the power form
overstates its magnitude. We test how this local cooling affects
image quality over a complete run as the sampling temperature changes.

\subsection{Temperature reverses the effect of confidence ranking}
\label{sec:law-when}
On aMUSEd at guidance $g=4$ and 12 steps, random positions work best at the tested
temperature $s=0.8$. Confidence ranking helps at higher temperatures, but the
preferred strength changes. As $s$ falls from 1.25 to 1.0, the best tested noise
multiplier rises from $r=2$ to $r=6$, meaning weaker ranking (Appendix~\ref{app:amused-sweep}).

\paragraph{Assumptions behind the temperature rule.}
Near the optimum, less cooling should be needed. Extending this intuition
to complete generation requires two assumptions at fixed guidance.
\begin{enumerate}[leftmargin=*,nosep]
\item With random positions, performance on the chosen metric improves as temperature approaches a
single optimum and deteriorates beyond it.
\item Over a full run, ranking at temperature $s$ gives approximately the same
performance as random positions at the lower temperature $s'$ that the power
form predicts for the sampler's scoring rule (Section~\ref{sec:model}).
\end{enumerate}

\paragraph{Qualitative predictions of implicit cooling.}
Under these assumptions, ranking helps only when its cooling moves the sampler
toward the optimum. Writing $s^\star$ for the optimum under random positions gives three predictions
(Appendix~\ref{app:model}):
\begin{itemize}[leftmargin=*,nosep]
\item \textbf{L1:} Above $s^\star$, a suitable ranking strength improves performance.
\item \textbf{L2:} At or below $s^\star$, no ranking strength improves performance.
\item \textbf{L3:} The optimal strength decreases as temperature approaches $s^\star$
from above.
\end{itemize}
We approximate $s^\star$ by the best tested random-position temperature.

We tested L1 and L2 on Meissonic-1024, LaViDa-O and MMaDA-8B, comparing
ranking with random positions at $s^\star$ and at a higher temperature (Table~\ref{tab:temperature-tests}). Guidance and step count stay fixed.
For MMaDA, we specified the predictions before seeing any temperature or
ranking results. We observed the reversal on MMaDA at $r=16$ and on
Meissonic at all three tested strengths. On LaViDa-O, all
five strengths improve alignment at the higher temperature.
The aMUSEd sweep illustrates the strength trend in L3 (Appendix~\ref{app:ladders}).

\begin{table}[!htb]
\centering\footnotesize
\caption{\textbf{Temperature-dependent ranking gains across four models.}
Guidance and steps are fixed per model, and $s^\star$ is the best tested
random-position temperature. The aMUSEd sweep tests the strength trend. The
others compare ranking at $s^\star$ and a hotter temperature. See
Appendix~\ref{app:ladders} for sweeps and criteria.}
\label{tab:temperature-tests}

\setlength{\tabcolsep}{2.5pt}
\renewcommand{\arraystretch}{1.05}
\begin{tabularx}{\linewidth}{
@{}
>{\raggedright\arraybackslash}p{.27\linewidth}
>{\centering\arraybackslash}p{.13\linewidth}
>{\centering\arraybackslash}p{.17\linewidth}
>{\raggedright\arraybackslash}X
@{}}
\toprule
Model (guidance, steps) &
\shortstack{Metric / $s^\star$} &
Temperatures &
Result \\
\midrule

aMUSEd-256 $(g=4,12)$ &
FID / 0.8 &
$1.25\to1.0$ &
Best $r$: $2\to6$, giving weaker ranking nearer $s^\star$ \\

Meissonic-1024 $(g=3,64)$ &
FID / 1.0 &
$1.0,\ 1.4$ &
All three strengths hurt at 1.0 but help at 1.4 \\

LaViDa-O $(w=4,32)$ &
CLIP-H / 0.8 &
$0.8,\ 1.6$ &
No clear gain at 0.8 with the released strength. All five strengths help at 1.6 \\

MMaDA-8B $(w=3.5,15)$ &
FID / 1.0 &
$1.0,\ 1.4$ &
No significant gain at 1.0. Three of four strengths help at 1.4 \\

\bottomrule
\end{tabularx}
\end{table}

\subsection{Little FID gain remains after calibration}
\label{sec:calibration}\label{sec:constructive}\label{sec:practice}
\label{sec:independent}\label{sec:confirmation}
Although both samplers use the same temperature in Table~\ref{tab:temperature-tests},
implicit cooling can shift the optimum for confidence ranking. We therefore
tune each sampler's temperature separately and adjust the ranking noise while
holding guidance, step count and metric fixed (Table~\ref{tab:collapse}).

\begin{table}[!htbp]
\centering\footnotesize
\caption{\textbf{Confidence ranking after separate temperature calibration.}
Gain is random-position FID minus ranking FID. Upper is a one-sided 95\% limit
for each gain. Intervals are 95\%, except $^\dagger$97.5\%.
We tune on separate prompts or seeds and fix guidance and step count
within each comparison (Appendix~\ref{app:tost}).}
\label{tab:collapse}
\setlength{\tabcolsep}{2.5pt}
\renewcommand{\arraystretch}{1.0}
\begin{tabular}{@{}lrcrlr@{}}
\toprule
Model (guidance, steps) & Images/arm & Rand.\ $s$ & Random FID & FID gain [interval] & Upper \\
\midrule
aMUSEd $(g=4,12)$ & $8\times4{,}000$ & 0.8 & 37.18 & $-0.20\ [-0.53,0.13]$ & $0.06$ \\
Meissonic $(g=3,64)$ & 700 & 1 & 70.61 & $-0.84\ [-2.43,0.89]$ & $0.62$ \\
Meissonic $(g=6,64)$ & 10,000 & 1 & 31.85 & $-0.83\ [-1.22,-0.46]$ & $-0.51$ \\
MMaDA$^\dagger$ $(w=3.5,15)$, original & 1,400 & 1 & 49.81 & $+0.13\ [-1.75,1.38]$ & $1.01$ \\
\quad expanded menu$^\ast$ & 1,200 & 0.9 & 54.73 & $-1.49\ [-2.85,0.15]$ & $-0.08$ \\
\quad second panel & 1,400 & 1 & 49.93 & $-1.32\ [-3.16,-0.28]$ & $-0.46$ \\
LaViDa-O $(w=4,32)$, original grid & 4,900 & 0.8 & 31.57 & $+1.37\ [0.91,1.97]$ & $1.91$ \\
\quad same prompts, finer grid & 4,900 & 0.95 & 30.69 & $+0.49\ [-0.01,0.99]$ & $0.91$ \\
\quad new prompts, finer grid & 2,300 & 0.95 & 37.53 & $+0.83\ [0.10,1.55]$ & $1.44$ \\
MaskGIT $(3,8)$ & 50,000 & 0.775 & 6.54 & $+0.33\ [0.24,0.43]$ & $0.41$ \\
MaskGIT $(3,16)$ & 50,000 & 0.9 & 5.66 & $+0.19\ [0.09,0.27]$ & $0.26$ \\
MaskGIT $(3,32)$ & 50,000 & 0.925 & 5.39 & $+0.14\ [0.06,0.23]$ & $0.22$ \\
\bottomrule
\end{tabular}
\par\vspace{2pt}
\begin{minipage}{0.97\linewidth}\scriptsize
$^\ast$Nine ranking settings are searched on 200 of the preceding 1,400 prompts and evaluated on
the other 1,200, so the first two MMaDA rows overlap. The first two LaViDa-O rows share one prompt
set. The aMUSEd
interval is Student-$t$ over eight seed blocks on the same 2,000 prompts, with two images per prompt, and its random FID is the block mean.
\end{minipage}
\end{table}

After calibration, ranking retains small FID gains on LaViDa-O and MaskGIT,
whereas random positions lead by 0.83 FID on Meissonic at $g=6$ and by 1.32
on a second panel of 1,400 MMaDA prompts. On LaViDa-O, refining the temperature
grid for random positions reduced ranking's gain from 1.37 to 0.49 FID on the
same prompts. With the finer grid, ranking gained 0.83 FID on 2,300 further prompts.

Because these estimates vary in precision, we compute a one-sided 95\% upper
limit on ranking's FID gain for each comparison separately. The largest of the
12 limits at standard step counts is 1.91 FID (Appendix~\ref{app:tost}), though
intervals can be wider at fewer steps (Appendix~\ref{app:fewstep}).

\subsection{Random positions improve FID at the MMaDA and Meissonic defaults}
\label{sec:released}
Even without tuning, replacing confidence ranking with random positions at the
released temperature and guidance improves FID by 14.1 on MMaDA and 13.9 on Meissonic
(Appendices~\ref{app:v32} and~\ref{app:hgeneval}).

Further lowering guidance improves Meissonic's FID but reduces GenEval,
whereas the GenEval change from switching to random positions alone is uncertain
(Table~\ref{tab:hgeneval} in Appendix~\ref{app:calibration}).

\subsection{Changing the committed values alone reproduces the reversal}
\label{sec:law-controls}
The reversal on MMaDA could arise from changes in committed values, selected
positions or even commit counts. In the released MMaDA sampler, ties between bfloat16 (BF16)
scores can change how many tokens a step commits. We repeated the comparison on
700 further prompts with exactly matched counts at every step. Relative to random positions,
confidence ranking worsened FID by 5.1 at $s=1.0$ and improved it by 17.9 at $s=1.4$.

To test whether this reversal requires ranking the positions, we kept the same
counts but chose positions uniformly at random and drew each committed value
from Eq.~\eqref{eq:finite-gate-main} instead of the proposal. This value-only
sampler reproduced both directions, worsening FID by 4.5 at $s=1.0$ and
improving it by 16.3 at $s=1.4$ (Appendix~\ref{app:v32}).

We extended the comparison to all five models, using the temperature chosen
for ranking in each setting. To test the choice of positions, we also
ranked positions as usual but replaced the winning candidates with fresh
draws from the proposal. Table~\ref{tab:factorial} compares
both interventions with confidence ranking and random positions. For MMaDA,
we reran all four samplers on the same prompts and seeds using a single GPU
architecture (Appendix~\ref{app:factorial}).

\begin{table}[H]
\centering\footnotesize
\caption{\textbf{How much of the FID gain can each intervention recover?}
The baseline U draws proposal values at random positions. C retains the ranked
candidates. V draws finite-gate values at random positions. P ranks positions
and draws fresh proposal values. Each row fixes the temperature selected for
ranking and the nominal commit schedule. A gain of X over Y is
$\mathrm{FID}(\mathrm{Y})-\mathrm{FID}(\mathrm{X})$.
The percentage compares V's gain over U with C's gain over U.
Brackets give 95\% intervals (Appendix~\ref{app:interventions}).}
\label{tab:factorial}
\setlength{\tabcolsep}{2pt}
\renewcommand{\arraystretch}{1.0}
\begin{tabular}{@{}l@{\hspace{8pt}}l@{\hspace{10pt}}r@{\hspace{14pt}}r@{\ }l@{\hspace{14pt}}r@{\ }l@{\hspace{14pt}}r@{\ }l@{}}
\toprule
Model (steps) & $s$ & \shortstack{Ranking\\C$-$U} & \multicolumn{2}{c}{\shortstack{Values only\\\% recovered}} & \multicolumn{2}{c}{\shortstack{Redraw after ranking\\P$-$U}} & \multicolumn{2}{c}{\shortstack{Residual\\C$-$V}} \\
\midrule
aMUSEd (12) & 1.0 & $+4.65$ & $104$ & $[88,124]$ & $-0.34$ & $[-1.31,0.58]$ & $-0.20$ & $[-0.98,0.53]$ \\
Meissonic (64) & 1.4 & $+33.16$ & $95$ & $[89,100]$ & $+3.63$ & $[0.25,6.46]$ & $+1.73$ & $[-0.08,3.61]$ \\
MMaDA (15) & 1.4 & $+17.43$ & $96$ & $[85,111]$ & $+6.66$ & $[3.19,10.10]$ & $+0.70$ & $[-1.34,3.10]$ \\
LaViDa-O (32) & 1.6 & $+102.23$ & $99$ & $[97,101]$ & $+14.55$ & $[10.71,19.75]$ & $+1.25$ & $[-0.55,3.17]$ \\
MaskGIT (8) & 1.025 & $+8.67$ & $98$ & $[97,99]$ & $+0.21$ & $[-0.04,0.44]$ & $+0.17$ & $[0.08,0.26]$ \\
MaskGIT (16) & 1.15 & $+12.29$ & $100$ & $[99,100]$ & $+0.06$ & $[-0.21,0.34]$ & $+0.04$ & $[-0.07,0.12]$ \\
MaskGIT (32) & 1.125 & $+7.17$ & $100$ & $[99,101]$ & $-0.05$ & $[-0.25,0.16]$ & $+0.01$ & $[-0.07,0.10]$ \\
\bottomrule
\end{tabular}
\end{table}

Across the seven settings in Table~\ref{tab:factorial}, changing values alone
recovers 95--104\% of ranking's FID gain. Yet ranked positions with proposal
values also help on Meissonic, MMaDA and LaViDa-O. On LaViDa-O, the value-only
sampler recovers 99\% of the gain, leaving a gap of 1.25 FID. On the same
prompts, ranking positions and then drawing fresh values improves FID by
14.55 over random positions. On both LaViDa-O and MMaDA the gains from the
two interventions sum to more than ranking's gain (Appendix~\ref{app:factorial}).
Neither gain can therefore be read as a share of the total.

Both interventions draw values independently at the selected positions.
Under confidence ranking, however, candidates compete for the same $k$ slots,
so their values can remain dependent given the selected set. To preserve this
dependence, we compared ranked and random sets on 2,500 other LaViDa-O prompts
using the same joint distribution of values conditional on the selected set.
Ranking improved FID by 1.09 over random selection
(98.3\% interval $[0.17,2.07]$, Appendix~\ref{app:joint}).
Changing the committed values alone can thus reproduce nearly all of ranking's
FID gain even when the choice of positions matters.

\subsection{The finite-gate law gives a starting point for ranking strength}
\label{sec:law-strength}\label{sec:boundaries}
If ranking helps mainly through cooling, a good strength should bring the
effective temperature close to the random-position optimum.
For each noise multiplier, we average the power-form temperatures over steps,
weighted by commit counts. With the finite gate, we instead average the entropy
of committed values, weighting positions by commit probability and steps by
commit count. Matching this average to the random-position entropy curve gives
one temperature for the run. Each method recommends the multiplier whose
predicted temperature is closest to the random-position optimum. This summary
can hide differences across positions captured by the KL projection in Section~\ref{sec:model}
(Appendix~\ref{app:gate-shape}).

On MMaDA-8B at $s=1.7$, we fixed both recommendations using random-position
runs on 64 earlier prompts with matched seeds across temperatures, then
evaluated them on 700 other prompts.

\begin{table}[!htb]
\centering\footnotesize
\caption{\textbf{Ranking-strength recommendations on MMaDA-8B.}
At $s=1.7$, $w=3.5$ and 15 steps, positive gains favor the listed sampler over its
reference on 700 evaluation prompts. Intervals are 97.5\%.
}
\label{tab:rule-strength}
\setlength{\tabcolsep}{5pt}
\renewcommand{\arraystretch}{1.08}
\begin{tabular}{@{}lcrl@{}}
\toprule
Sampler & Noise $r$ & FID gain & Reference \\
\midrule
Finite-gate recommendation & 4 & $-1.22\ [-4.40,1.21]$ & Best tested ($r=16$) \\
Power-form recommendation & 256 & $-17.67\ [-20.97,-13.81]$ & Best tested ($r=16$) \\
Best tested & 16 & $0$ & --- \\
Finite-gate recommendation & 4 & $+16.44\ [12.41,19.50]$ & Power form ($r=256$) \\
\bottomrule
\end{tabular}
\end{table}

The finite-gate law recommends $r=4$ and the power form $r=256$, while the
best tested multiplier is $r=16$ (Table~\ref{tab:rule-strength}). The finite-gate
choice is 1.2 FID worse than the best, compared with 17.7 for the power form.
The finite gate assigns $r=4$ and $r=16$ effective temperatures of 0.952 and
1.050, almost equally close to $s^\star=1.0$.

The finite-gate recommendation fell within one grid step of the best tested
strength in nine of ten sweeps, compared with seven for the power form
(Table~\ref{tab:rb-sweeps}). Both averaging over steps and using a coarse
temperature grid may explain the largest miss, on LaViDa-O. At the best tested strength, the effective
temperature was close to 0.95 at all three steps we examined, but the estimate
for the full run was 1.19. The recommendation also targeted 0.8, the best
temperature for random positions on the original grid, whereas a finer search
favored 0.95
(Appendix~\ref{app:strength-sweeps}).

We therefore use the recommendation as a starting point for a local search,
which found the best tested strength in all eight retrospective sweeps and
both prospective tests. On the four sweeps with 12 strengths, the search took
3.75 evaluations on average from the finite-gate recommendation, compared with
4.25 from the power-form recommendation and 5.6 from a random start
(Appendix~\ref{app:strength-sweeps}).

\section{How the scoring probability changes effective guidance}
\label{sec:score-guidance}
Even with guidance fixed for candidate sampling, position scoring can change
the prompt's influence on committed values.
For standard confidence scores, the power form scales the conditional and
unconditional logits equally, preserving guidance. Scoring with conditional
probabilities alone changes that balance by adding weight only to the conditional logits.

We study this effect with the controlled probe \textsc{Cond}. It draws candidate
values from the same guided proposal $q_{w,s}$ as \textsc{Conf}, but changes only
the log-probability term in (S2) to $\log q_{0,s,i}(X_i)$. Here
$q_{0,s}=\operatorname{softmax}(z_c/s)$ uses the prompt without CFG amplification.
Under the power form, the value retained at a fixed position has distribution
\[
\begin{aligned}
q^{\rm pow}_{\mathrm{Cond}}(x)
&\propto q_{w,s}(x)\,q_{0,s}(x)^{1/\tau}\\
&\propto\exp\!\left(\frac{(1+w+1/\tau)z_c(x)-wz_u(x)}{s}\right).
\end{aligned}
\]
Matching these logit coefficients with the proposal in Eq.~\eqref{eq:proposal}
gives the effective parameters.
\begin{samepage}
\begin{proposition}[Effective guidance of the conditional score]
\label{prop:cond}
Fix a sampling state, a position and $\tau>0$. If the commit probability of
\textnormal{\textsc{Cond}} is proportional to $q_{0,s}(x)^{1/\tau}$, its committed value has
distribution $q_{w',s'}$ with
\begin{equation}
s'=\frac{s\tau}{1+\tau},\qquad w'=\frac{w\tau}{1+\tau}.
\label{eq:cond-coords}
\end{equation}
\end{proposition}
\end{samepage}
Under the power form, \textsc{Cond} matches \textsc{Conf}'s implicit cooling
while lowering effective guidance (Appendix~\ref{app:model}).

\subsection{Controlled checks of effective guidance}
\label{sec:coefficient-check}\label{sec:coefficient-precision}
At fixed MMaDA-8B states ($w=3.5$, $s=1$, $\tau=0.3$), we fit one temperature
and guidance per state to tokens retained by Gumbel top-1 selection. To make
selection sparse, we let 64 independently sampled copies of each position
compete for a single slot. With double-precision (FP64) CFG the fitted guidance
is 0.8104, close to the prediction of 0.8077. With the same model outputs
and the release's BF16 arithmetic, the estimate is 1.1126. Both rounding and estimation
error matter (Table~\ref{tab:precision-controls} in Appendix~\ref{app:coefficient-checks}).

To assess the effect on prediction, we fit each position separately and
compare held-out log likelihoods, the average log probabilities assigned
to committed tokens in independent draws.
With 1\% of candidates selected in BF16 and 32,768 training draws per state,
fixing guidance at $21/26$ and refitting temperature reduces held-out log
likelihood by 0.015 nats per token relative to fitting both parameters
(Appendix~\ref{app:projection}).

For denser commits, projecting the finite-gate law onto the temperature--guidance
family gives held-out likelihoods as high as or higher than fitting both
parameters from repeated selections on MMaDA and aMUSEd states
(Table~\ref{tab:gate-local} in Appendix~\ref{app:projection}).

\subsection{The effect of guidance at matched temperatures}
\label{sec:model-traj}
To separate guidance from temperature, we compare two random-position samplers
in a 12-step aMUSEd-256 loop without re-masking. At each non-final step, \textsc{Rand+T} uses the temperature predicted
for \textsc{Conf} and keeps the original guidance. \textsc{Rand+T+G} uses the same
temperature but the guidance predicted for \textsc{Cond} in
Eq.~\eqref{eq:cond-coords}. At the final step both draw from the original proposal.
Each sampler generates two images per prompt for 2,000 prompts ($s=1$, $r=6$)
(Appendix~\ref{app:elambda}).

At original guidance $g=10$, \textsc{Rand+T+G} improves FID by 7.0 over
\textsc{Rand+T} (Table~\ref{tab:cross}b). Since their temperatures agree at every
step, this gain identifies a guidance effect beyond implicit cooling.

Both \textsc{Rand+T+G} and \textsc{Cond} also outperform the best random-position
sampler tested at fixed $g=10$. Ordinary guidance tuning remains a strong
alternative. On 512 development prompts, constant $g=4$ beats the predicted
schedule at matched temperatures
(Table~\ref{tab:guidance-control} in Appendix~\ref{app:elambda}).

\begin{table}[!htbp]
\centering\footnotesize
\caption{\textbf{Separating temperature and guidance effects on aMUSEd-256.}
Positive gains favor the first sampler: FID$_{4000}$ of the second minus the
first, or CLIP-B of the first minus the second. FID intervals are 97.5\%, except
95\% at $g=4$. In (b), the temperature baseline is the best random-position
sampler among five constant temperatures and \textsc{Rand+T}, at original
guidance $g=10$. Section~\ref{sec:model-traj} gives the shared generation settings.}
\label{tab:cross}
\setlength{\tabcolsep}{3.2pt}
\begin{tabular}[t]{@{}rll@{}}
\multicolumn{3}{@{}l}{(a) FID gains across guidance $g$}\\
\toprule
$g$ & Conf over Rand+T & Cond over Conf \\
\midrule
1.25 & $-1.74\ [-3.36,0.25]$ & not run \\
2 & $-0.93\ [-2.08,0.19]$ & $-1.62\ [-2.61,-0.64]$ \\
3 & $-0.35\ [-1.16,0.56]$ & $-0.80\ [-1.57,0.02]$ \\
4 & not run & $+0.04\ [-0.58,0.74]$ \\
10 & $-1.48\ [-2.60,-0.42]$ & $+5.03\ [4.07,6.23]$ \\
\bottomrule
\end{tabular}\par\medskip
\begin{tabular}[t]{@{}lll@{}}
\multicolumn{3}{@{}l}{(b) Guidance intervention at $g{=}10$}\\
\toprule
Comparison & FID gain & CLIP-B gain \\
\midrule
Rand+T+G over Rand+T (same temperature) & $+7.02\ [6.12,8.22]$ & $+0.0034\ [0.0026,0.0042]$ \\
Rand+T+G over temperature baseline & $+6.30\ [5.38,7.39]$ & $+0.0032\ [0.0025,0.0040]$ \\
Cond over temperature baseline & $+2.83\ [1.82,4.06]$ & $+0.0004\ [-0.0004,0.0013]$ \\
\bottomrule
\end{tabular}
\end{table}

\subsection{Conditional scoring across guidance levels}
The gain from lowering effective guidance should reverse when the original
guidance falls below the optimum. On aMUSEd, switching from \textsc{Conf} to \textsc{Cond}
worsens FID by 1.62 at $g=2$ and improves it by 5.03 at $g=10$
(Table~\ref{tab:cross}a). In the same experiments, \textsc{Rand+T} is never
significantly worse than \textsc{Conf} at the tested guidance levels.

Conditional scoring also improves FID on Meissonic at $g=9$, though the
predicted loss at $g=1.5$ is uncertain. On MMaDA, the estimated gain increases from
$w=1$ to $w=7$, but the interval for the increase includes zero. FID for \textsc{Conf} continues to improve through $w=7$, the
highest guidance tested (Table~\ref{tab:coord-confirm} in Appendix~\ref{app:cm}).

\section{Related work}
\label{sec:related}
\paragraph{Implicit temperature and softened ranking.}
\citet{demystifying} explain confidence ranking as implicit cooling and recover
most of its MAGE benefit by adjusting the random-position temperature.
On class-conditional MaskGIT, they tie this adjustment to ranking noise,
whereas we tune each sampler's temperature independently (Appendix~\ref{app:maskgit}).
\citet{twotemperatures} introduce separate token and position temperatures to
improve diversity in diffusion language models. Their tempered low-confidence rule
uses the same family of weighted sampling schemes without replacement as Gumbel ranking.
Our finite-gate analysis accounts for saturation when many positions are
committed at once and for distinct sampling and scoring probabilities.

\paragraph{Confidence-based decoding in masked models.}
LLaDA retains high-confidence candidates \citep{llada}, while Fast-dLLM uses
confidence thresholds for adaptive parallel decoding \citep{fastdllm}.
EB-Sampler constrains the entropy of parallel commits \citep{ebsampler},
KLASS uses KL-based stability estimates \citep{klass}, and ReMDM allows decoded
tokens to be re-masked \citep{remdm}. ReMDM also tunes softmax temperatures
separately in image experiments. On images, Halton \citep{haltonscheduler},
LPD \citep{lpd} and attention-based UNCAGE \citep{uncage} alter position selection.
For candidate-based rules, the controls in Section~\ref{sec:law-controls}
test the effects of changing positions and values separately.

\paragraph{Guidance and evaluation.}
In text generation, \citet{timeagnostic} trace sampler gains to a numerical precision error
that lowers effective temperature, and \citet{reevalremasking} show that
re-masking benefits depend on decoding settings. For images,
\citet{guidance_matters} establish the importance of guidance calibration,
while \citet{maskedcfgnorm} study guidance normalization and schedules.
Our matched-temperature comparisons show that position scoring can change
effective guidance even when the candidate proposal stays fixed.

\section{Discussion and limitations}
\label{sec:discussion}\label{sec:scope}\label{sec:conclusion}
Together, the answers to Q1--Q3 show why temperature and guidance should be
controlled when evaluating ranking. At a shared temperature, changing only the
values at random positions recovers nearly all of ranking's FID gain
(Table~\ref{tab:factorial}). The remaining gap can reflect position preferences,
dependence between commits and approximation error, so it cannot isolate the
effect of position selection (Appendix~\ref{app:coverage-note}).

\paragraph{Scope of the conclusions.}
The finite-gate law approximates the distribution of a single committed value
at a fixed state. It does not predict which values will provide useful context
for later steps. The temperature rule adds the two assumptions of
Section~\ref{sec:law-when}, and the strength recommendation further summarizes
a run by one temperature.
\label{sec:law-guidance}
The rule holds guidance fixed. Treating guidance as a proxy for distance to the
temperature optimum gave incorrect predictions in all three guidance sweeps
(Appendix~\ref{app:guidance-ladders}).

Our calibrated comparisons use finite temperature grids and standard step
counts. Separate tests on fresh seeds establish equivalence within $\pm1$
FID for five settings on aMUSEd and MaskGIT (Appendix~\ref{app:tost-fixed}).
We match sample sizes because FID retains finite-sample bias \citep{fidinf}.

The fraction of the gain recovered by changing values alone can vary with
the sampling settings. At four steps on MaskGIT, this fraction was 63\% in
one experiment and 97\% in another. The schedule, temperature, ranking noise
and sample size all differed between the two (Appendix~\ref{app:maskgit-settings}).
\label{sec:positions}
For rules that choose positions independently of candidate values, such as
Halton and LPD, the gains vary with guidance and model (Appendix~\ref{app:positions}).

\paragraph{Implications for evaluation.}
Calibrating on FID can leave ranking with a small advantage in text alignment.
On the second MMaDA panel, for example, random positions improve FID by 1.32
while ranking improves CLIP-L by 0.00216 (Appendix~\ref{app:beyond-fid}).
For compositional accuracy, we compared the samplers on Lumina-DiMOO
\citep{xin2025lumina} after tuning each directly on GenEval. At both step
counts, the intervals allow gains and losses for ranking
(Appendix~\ref{app:lumina-geneval}).

The guidance comparison on aMUSEd illustrates a similar issue. The predicted
schedule improves on fixed guidance at $g=10$, but a constant $g=4$ gives
lower FID in development (Section~\ref{sec:model-traj}). We therefore recommend
tuning each sampler's temperature on the metric of interest and, when scoring
changes effective guidance, tuning guidance as well.

\label{maintext:end}
\clearpage
\subsection*{Acknowledgments}
This research is supported by the MoE AcRF Tier 2 grant (MOE-T2EP20223-0001) and a research grant from Goertek.
\subsection*{AI use statement}
Generative AI tools assisted with language editing, searching for relevant literature, debugging and executing analysis code, and checking mathematical arguments. The authors independently verified the cited literature, source code, experimental outputs, numerical results, and mathematical arguments. The authors take full responsibility for the final content of the paper.
\begingroup
\raggedright
\bibliographystyle{iclr2027_conference}
\bibliography{references,additional,supplement}
\endgroup
\clearpage
\appendix
\section{Sampling and evaluation protocols}
\label{app:protocol}

\paragraph{Code and settings.}
The repository at
{\urlstyle{same}\mbox{\url{https://github.com/marxwhat-bit/positions-or-values}}}
offers samplers, configurations, prompts, seeds and analysis scripts for
Tables~\ref{tab:temperature-tests}--\ref{tab:cross}. For Table~\ref{tab:rule-strength},
the code evaluates five fixed noise multipliers, including both recommendations from
Section~\ref{sec:law-strength}.

Table~\ref{tab:models} gives the released settings. In aMUSEd, Meissonic and
MMaDA, committed tokens keep a large finite score, so ranking noise can
re-mask them. We specify when we disable re-masking.
At zero ranking noise the released LaViDa-O code multiplies zero by
$-\infty$ in BF16, giving 48 NaNs in eight steps of one replay. We use log
probabilities directly at zero noise and exclude the initial study that ran
the uncorrected branch.

\begin{table}[H]
\centering\scriptsize
\caption{\textbf{Sampler settings of each release.} $N$ is the number of image tokens, $T$ the
number of steps, $t=0,\ldots,T-1$ the step, and $n_t$ the number of positions still masked
before step $t$. Released values are those of the public code. A dash marks a setting varied
and specified in our studies. Position scores use either the sampling probabilities $q_{w,s}$
(Eqs.~\eqref{eq:proposal} and~\eqref{eq:score}) or probabilities at temperature 1, $q_{w,1}$.
The latter gives $s'=s\tau/(s+\tau)$ under the power-form approximation
(Section~\ref{sec:model}). Every release commits all remaining positions in the last step.}
\label{tab:models}
\setlength{\tabcolsep}{3pt}
\begin{tabular}{@{}>{\raggedright\arraybackslash}p{.23\linewidth}rr>{\raggedright\arraybackslash}p{.34\linewidth}>{\raggedright\arraybackslash}p{.15\linewidth}@{}}
\toprule
\multicolumn{5}{@{}l}{\textbf{(a) Released parameters and position scores}} \\
Model & $N$ & $T$ & Guidance, temperature, noise & Score probabilities \\
\midrule
aMUSEd-256 \citep{amused} & 256 & 12 & $g{=}10$, $s{=}1$, $r{=}1$ & $q_{w,s}$ \\
Meissonic-1024 \citep{meissonic} & 4,096 & 64 & $g{=}9$, $s{=}1$, $r{=}1$ & $q_{w,s}$ \\
MMaDA-8B \citep{mmada} & 1,024 & 15 & $w{=}3.5$, $s{=}1$, $r{=}1$ & $q_{w,s}$ \\
LaViDa-O \citep{lavidao} & 4,096 & 32 & $w$: ---, $s{=}0.8$, $a{=}5$ & $q_{w,1}$ \\
H-MaskGIT-B, -S \citep{haltonscheduler} & 256 & --- & $w$: ---, $s{=}1$, $\tau_0{=}4.5$ & $q_{w,s}$ \\
MaskBit \citep{maskbit} & 512 & --- & $w$: ---, $s{=}1$, $r{=}8.2$ & $q_{w,1}$ ($s{=}1$ only) \\
\bottomrule
\end{tabular}
\par\smallskip
\begin{tabular}{@{}>{\raggedright\arraybackslash}p{.20\linewidth}>{\raggedright\arraybackslash}p{.32\linewidth}>{\raggedright\arraybackslash}p{.43\linewidth}@{}}
\toprule
\multicolumn{3}{@{}l}{\textbf{(b) Step schedules}} \\
Model & Ranking noise $\tau_t$ & Positions kept masked after step $t$ \\
\midrule
aMUSEd, Meissonic & $2r\,(1-t/(T-1))$ & $\lfloor N\cos(\pi(t{+}1)/2T)\rfloor$, clipped to $[1,n_t-1]$ \\
MMaDA-8B & $r\prod_{j=1}^{t+1}(1-j/T)$ & Same cosine schedule and clipping as aMUSEd \\
LaViDa-O & $a\,\alpha_t$, where $\alpha_t=0.5+0.5\cos(\pi t/2(T{-}1))$ & Released shift schedule with shift 5: few tokens committed early and most late \\
H-MaskGIT-B, -S & $\tau_0\,(1-t/(T-1))$ & $N$ minus $\max\{\lfloor N(1-\tfrac{2}{\pi}\arccos\tfrac{t}{T-1})\rfloor,t{+}1\}$ \\
MaskBit & $r\,(1-(t{+}1)/T)$ & $\lfloor N\tfrac{2}{\pi}\arccos\tfrac{t+1}{T}\rfloor$, clipped to $[1,n_t-1]$ \\
\bottomrule
\end{tabular}
\par\smallskip\footnotesize The aMUSEd-512 studies use the aMUSEd sampler with $N{=}1{,}024$.
Our LaViDa-O runs use guidance 4 unless stated, and the factor $\alpha_t$ is read from the recorded
runs. For H-MaskGIT, ranking noise denotes the first-step value $\tau_0$. MaskBit has 256
positions with two codebook splits each.
\end{table}

\paragraph{FID.}
We use clean-fid's PIL bicubic resizing and torch-fidelity's
\texttt{inception-v3-compat} feature extractor with checkpoint
\path{weights-inception-2015-12-05-6726825d.pth} \citep{fid,torchfidelity,cleanfid}. We resize generated images directly
to $299\times299$, using floating-point decoder outputs before 8-bit conversion
for aMUSEd and MaskGIT-PyTorch and decoded PNGs for the other three models.
For the 30,000 COCO reference images \citep{coco}, we first resize the shorter
side to 256 pixels and take a central $256\times256$ crop. Preprocessing and
reference images stay fixed across arms. Appendix~\ref{app:maskgit} specifies
the ImageNet reference.

\paragraph{Alignment and diversity.}
CLIP-B and CLIP-L measure cosine alignment with ViT-B/32 and ViT-L/14
\citep{clip} in FP16 for aMUSEd and FP32 for the other models' PNGs.
Both CLIP-H implementations use the same
\href{https://huggingface.co/laion/CLIP-ViT-H-14-laion2B-s32B-b79K/tree/1c2b8495b28150b8a4922ee1c8edee224c284c0c}{LAION ViT-H/14 checkpoint}.
On 241 LaViDa-O GenEval prompts we use OpenCLIP 3.3.0 \citep{openclip}
with its validation transform. On COCO we use the Transformers port with
the ViT-L/14 processor. Comparisons stay within each implementation.
Diversity is within-prompt CLIP cosine distance. We also report within-prompt
learned perceptual image patch similarity (LPIPS) \citep{lpips}.
GenEval \citep{geneval} uses fixed detection thresholds and weights its six tasks equally.

\paragraph{Generation environments.}
We used NVIDIA RTX 6000 Ada and RTX PRO 6000 Blackwell GPUs with PyTorch 2.7.0
and CUDA 12.8 by default. The transformers used FP16 for aMUSEd and MaskGIT-PyTorch,
FP32 for Meissonic and BF16 for MMaDA and LaViDa-O. The aMUSEd, MMaDA and
MaskGIT-PyTorch decoders used FP32. The aMUSEd random-position sweep ran on
Blackwell with PyTorch 2.8. LaViDa-O ran on Ada with PyTorch 2.6.0 and CUDA 12.4.
The joint-law test (Appendix~\ref{app:joint}) used this Ada configuration for
1,700 prompts and Blackwell with PyTorch 2.7 and CUDA 12.8 for 800, keeping each
prompt's four arms on the same device.

\paragraph{Intervals.}
Paired-prompt bootstraps keep all draws of a prompt together. Unless specified
otherwise, we use basic intervals for FID and percentile intervals for CLIP.
For MMaDA we use percentile FID intervals for the value-only comparisons in
Table~\ref{tab:mmada-main} and the expanded search in Table~\ref{tab:collapse}.
In Tables~\ref{tab:factorial} and~\ref{tab:rb-factorial} we use basic intervals for
FID differences and percentile intervals for recovery ratios.
In Table~\ref{tab:c-predict}, observed gains use
basic intervals and predicted gains and residuals use percentile intervals.
MaskGIT-PyTorch resamples paired seeds within classes. The aMUSEd eight-block
evaluation uses Student-$t_7$ intervals over independent seed blocks, conditional
on the shared prompts. We specify multiplicity corrections within studies and
make none across studies.

\paragraph{Planned and exploratory comparisons.}
\label{app:registration}
We developed the temperature rule on aMUSEd-256 and specified the tests
on the other three text-to-image models before generating the test images.
Appendices~\ref{app:v32} and~\ref{app:tuning-ledger} document prompt reuse
and Appendix~\ref{app:strength-sweeps} distinguishes prospective from
retrospective searches. In earlier tests, drawing finite-gate values at random positions met
three of four criteria. At low ranking noise all three sets of predictions
failed. We also found no support for the prediction that the information conveyed
by the order would explain the gains. Our predictions about step count also failed (Appendix~\ref{app:prospective}).

\section{Committed values at a fixed sampling state}
\label{app:model}
Fix a sampling state and keep earlier commits fixed. Draw $X_i\sim q_i$ and standard Gumbels $G_i$ independently
for $m$ masked positions. Commit the $k$ largest scores
$S_i=\log h_i(X_i)+\tau G_i$, with $1\le k\le m$ and $\tau>0$.
The proposals have finite support, with $h_i>0$ on that support. For
standard confidence scores, $h_i=q_i$.

\paragraph{From selection to committed values.}
Given scoring probability $\rho=h_i(x)$, let $\pi_i(\rho)$ be the chance of
committing position $i$. This probability is nondecreasing in $\rho$ because raising
the score can only improve the rank. By Bayes' rule, the committed value has
probability proportional to $q_i(x)\pi_i(h_i(x))$, the likelihood tilt of
\citet{demystifying} in Eq.~\eqref{eq:tilt} when $h_i=q_i$.
The normalizing constant $Z_i$ is the inclusion probability, so $\sum_i Z_i=k$.

For $k<m$, the $k$th largest competing score $W_{i,k}$ is independent of
$(X_i,G_i)$. The Gumbel distribution function $\exp(-e^{-z})$ gives
\begin{equation}
\pi_i(\rho)=\Pr(\log\rho+\tau G_i>W_{i,k})=\mathbb E[f_{W_{i,k}}(\rho)],
\qquad f_t(\rho)=1-\exp[-(\rho/e^t)^{1/\tau}].
\label{eq:gate-derivation}
\end{equation}
Conditional on the candidates, Gumbel ranking samples successively without
replacement with weights $h_i(X_i)^{1/\tau}$ \citep{gumbel_topk}.
Following the fixed-threshold approximation for such schemes
\citep{rosen1972,rosen2001order}, we replace $W_{i,k}$ by a common
$t=\log\theta$. The expected count $\sum_{i,x}q_i(x)f_t(h_i(x))$ decreases
continuously and strictly from $m$ to zero, giving a unique threshold for
Eq.~\eqref{eq:finite-gate-main}. At $k=m$ all values retain their proposal laws.

\begin{proposition}[Implicit temperature, \citealp{demystifying}]
\label{prop:coords}
If $\pi_i(\rho)\propto\rho^{1/\tau}$ and $h_i=q_i=q_{w,s,i}$, the committed
value has distribution $q_{w,s',i}$ with $s'=s\tau/(1+\tau)$.
\end{proposition}

\paragraph{Proof of Propositions~\ref{prop:coords} and~\ref{prop:cond}.}
Write $d=z_c-z_u$ and suppress the position index. Let $v$ and $u$ be the guidance and temperature used for scoring. With
proposal $q_{w,s}$ and scores based on $q_{v,u}$, the power form gives
\[
\log q^{\rm pow}(x)
=\left(\frac1s+\frac1{u\tau}\right)z_c(x)
 +\left(\frac ws+\frac v{u\tau}\right)d(x)+C,
\]
where $C$ is constant in $x$. Matching Eq.~\eqref{eq:proposal} yields
$s'=su\tau/(u\tau+s)$ and $w'=(wu\tau+vs)/(u\tau+s)$.
At $u=s$, \textsc{Conf} ($v=w$) preserves $w$, while \textsc{Cond} ($v=0$)
gives $w'=w\tau/(1+\tau)$. LaViDa-O uses $u=1$ and $v=w$, giving
$s'=s\tau/(s+\tau)$ at unchanged guidance. \hfill$\square$

\begin{proposition}[Entropy bounds for committed values]
\label{prop:entropy}
For $h_i=q_i$, let $q_i^{\rm pow}(x)\propto q_i(x)^{1+1/\tau}$.
For either the exact law $p=\widetilde q_i$ or the finite-gate law
$p=\widehat q_i$, we have $H(q_i^{\rm pow})\le H(p)\le H(q_i)$.
\end{proposition}

\paragraph{Proof.}
Order the positive entries of $q_i$ as $q_1\ge\cdots\ge q_d$. For $k<m$,
both gates have the form $f(\rho)=\mathbb E[1-e^{-A\rho^b}]$, where
$b=1/\tau$ and $A=e^{-W_{i,k}/\tau}$ or $e^{-t/\tau}$.
Write $p_j\propto q_j f(q_j)$ and $v_j\propto q_j^{1+b}$.
Since $f$ increases, $p_j/q_j$ is nonincreasing in $j$. The ratio
$f(\rho)/\rho^b$ decreases in $\rho$ because $(1-e^{-z})/z$ decreases for
$z>0$. Hence $v_j/p_j$ is also nonincreasing in $j$. Each ratio crosses one
at most once, so every leading prefix carries at least as much mass under $v$
as under $p$, and under $p$ as under $q$. Schur concavity of entropy gives
$H(v)\le H(p)\le H(q)$. For $k=m$, $p=q$ and the same argument applies to
$v_j/q_j$. \hfill$\square$

\paragraph{From local cooling to the temperature rule.}
For fixed guidance, suppose the loss $F(s)$ under random positions falls
strictly up to $s^\star$ and rises strictly thereafter. If ranking gives
the full-run loss $F(s\tau/(1+\tau))$, increasing $\tau$ raises the effective
temperature from zero toward $s$. For $s>s^\star$, the minimum occurs at
$\tau^\star=s^\star/(s-s^\star)$, which rises as $s$ falls toward $s^\star$.
For $s\le s^\star$, any finite $\tau$ increases loss.
These are the predictions L1--L3 in Section~\ref{sec:law-when}.
The boundary $s^\star(w)=s$ need not occur at the best guidance for fixed $s$.
Proposition~\ref{prop:entropy} concerns one token and cannot establish the
full-run assumption (Appendix~\ref{app:elambda}).

\subsection{Joint commits and the choice of positions}
\label{app:mathematics}\label{app:coverage-note}
At a fixed state, write the joint law of the selected set $S$ and its values as
$K(S,x_S)=a(S)b(x_S\mid S)$. Random positions with proposal values give
$K^I(S,x_S)=U(S)q_S(x_S)$, with $U(S)=\binom{m}{k}^{-1}$ and
$q_S=\prod_{i\in S}q_i$. The chain rule gives
\begin{equation}
\operatorname{KL}(K\Vert K^I)
=\operatorname{KL}(a\Vert U)
+\mathbb E_{S\sim a}\operatorname{KL}\!\left(b(\cdot\mid S)\Vert q_S\right).
\label{eq:commit-chain}
\end{equation}
For fixed $S$, the second divergence measures both dependence among values and
deviations of their set-conditional marginals from $q_i$. By contrast,
Eq.~\eqref{eq:tilt} averages the marginal at $i$ over all selected sets
containing $i$. Even matching this marginal exactly leaves the joint law
undetermined. Appendix~\ref{app:joint} tests these distinctions separately.
The additive identity above applies to one-step KL divergence. It gives no
such decomposition of FID.

For instance, \textsc{Cond} and confidence ranking with mapped guidance
(Appendix~\ref{app:elambda}) have the same power-form value law in exact arithmetic.
On 120 shared aMUSEd states with 2,048 competing draws per state, the
largest mean TV between the numerical predictions was about 0.0018. Yet
their normalized inclusion probabilities $p_i=\Pr(i\in S)/k$ differ by 0.011--0.030 TV at step 0 and
0.031--0.116 at step 10, using normalized Rao--Blackwell estimates.
When half the remaining positions commit, their actual top-$k$ value laws
also differ by 0.08 TV at $g=4$ and 0.17 at $g=10$.

\subsection{Fitting temperature and guidance on real states}
\label{app:projection}
The finite-gate projection at each position minimizes
$\operatorname{KL}(\widehat q\Vert p_{a,b})$ for
$p_{a,b}\propto\exp(az+bd)$, with guided logit $z$ and
guidance direction $d=\log q_c-\log q_u$. For the conditional and
unconditional softmaxes at temperature one, $d$ equals $z_c-z_u$ up to
a constant across tokens. This gives temperature $1/a$ and guidance $w+b/a$.
At an interior optimum, $p_{a,b}$ and $\widehat q$ have equal expectations
of $z$ and $d$. The free fit maximizes likelihood using sample means from
training draws of committed tokens in place of the finite-gate expectations.
Both optimizations enforce $1/256\le a\le256$ and $-3.5a\le b\le12.5a$.

For \textsc{Cond}, Table~\ref{tab:gate-local} compares log likelihoods on
independent top-$k$ draws. We imposed four commit fractions at $\tau=0.3$
and compared each method with a fit that adjusts only temperature per
position.
The finite-gate projection uses no training draws and can outperform the free
fit when sample estimates are noisy. We fixed the MMaDA power-form criteria
before capturing states, the projection criteria before reading results,
and the aMUSEd criteria before examining those states.

At 1\% selection in BF16 on MMaDA, increasing training draws per state from
2,048 to 32,768 reduced the median per-position Fisher standard error of
guidance from 1.47 to 0.41, below the prespecified cutoff of 0.5.
At each state we take the weighted median of the fitted guidance values
across positions, weighting by training counts. We then average over two
states per prompt and 32 prompts.
With 32,768 draws the original solver gave $2.04\ [1.72,2.35]$ for \textsc{Cond}.
The solver used for Table~\ref{tab:gate-local} adds a nested search when
Newton iterations fail to find a feasible optimum. Refitting the same draws gave
$1.54\ [1.22,1.88]$. Only the refitted interval lies entirely below
the prespecified midpoint of 2.154 between the prediction (0.8077) and
the original guidance (3.5). It still excludes 0.8077. The corresponding \textsc{Conf} estimate was 3.50.
On 2,048 independent test draws per state, fixing \textsc{Cond} guidance at
$21/26$ and refitting temperature cost $0.015\ [0.010,0.020]$ nats per committed token.

An earlier MMaDA development test failed its guidance criterion,
recovering less than half the finite-gate gain. We centered the logits
after the initial estimates and reran every setting.
At native noise and commit counts, relative to fitting temperature alone,
the power form with both parameters fixed lost 2.21 nats for \textsc{Cond}
and 2.32 for \textsc{Conf}. The finite-gate law gained
$0.303\ [0.285,0.320]$ and $0.008\ [0.006,0.010]$, respectively.

\begin{table}[H]
\centering\footnotesize
\caption{\textbf{Predicting committed tokens on real sampling states.}
Each column is an imposed committed fraction, at ranking noise $\tau=0.3$.
(a) Held-out log-score gains over a per-position temperature fit, in nats per
committed token. The power-form guidance is fixed at its prediction and temperature
is fitted. The free fit estimates both parameters. The finite-gate projection takes
both from the law without fitting the sampled tokens.
(b) Guidance parameters from those two-parameter descriptions.
(c) The power-form gain divided by the free-fit gain. Ratios can be negative or exceed
one. We use step 8 on 32 new MMaDA prompts and step 5 on 20 aMUSEd development
prompts. Intervals are 95\%, clustered by prompt.}
\label{tab:gate-local}\label{tab:gate-domain}\label{tab:gate-coord}
\setlength{\tabcolsep}{2pt}
\renewcommand{\arraystretch}{1.12}
\begin{tabular}{@{}lllll@{}}
\toprule
 & \multicolumn{4}{c}{Committed fraction} \\
\cmidrule(l){2-5}
Model and method & 1\% & 4\% & 12\% & 33\% \\
\midrule
\multicolumn{5}{@{}l}{\textbf{(a) Log-score gain (nats/token)}} \\
\multicolumn{5}{@{}l}{\emph{MMaDA-8B}} \\
Power-form guidance $21/26$ & \shortstack[l]{$+0.108$\\$[0.097,0.120]$} & \shortstack[l]{$+0.109$\\$[0.097,0.121]$} & \shortstack[l]{$+0.074$\\$[0.062,0.084]$} & \shortstack[l]{$-0.043$\\$[-0.062,-0.026]$} \\
Free fit & \shortstack[l]{$+0.114$\\$[0.098,0.130]$} & \shortstack[l]{$+0.128$\\$[0.114,0.143]$} & \shortstack[l]{$+0.127$\\$[0.116,0.138]$} & \shortstack[l]{$+0.098$\\$[0.089,0.107]$} \\
Finite-gate projection & \shortstack[l]{$+0.252$\\$[0.224,0.284]$} & \shortstack[l]{$+0.192$\\$[0.176,0.211]$} & \shortstack[l]{$+0.151$\\$[0.140,0.163]$} & \shortstack[l]{$+0.103$\\$[0.094,0.112]$} \\
\addlinespace
\multicolumn{5}{@{}l}{\emph{aMUSEd-256}} \\
Free fit & \shortstack[l]{$+0.244$\\$[0.165,0.328]$} & \shortstack[l]{$+0.225$\\$[0.160,0.291]$} & \shortstack[l]{$+0.194$\\$[0.168,0.224]$} & \shortstack[l]{$+0.113$\\$[0.101,0.126]$} \\
Finite-gate projection & \shortstack[l]{$+0.545$\\$[0.429,0.671]$} & \shortstack[l]{$+0.332$\\$[0.276,0.390]$} & \shortstack[l]{$+0.213$\\$[0.187,0.241]$} & \shortstack[l]{$+0.115$\\$[0.103,0.128]$} \\
\midrule
\multicolumn{5}{@{}l}{\textbf{(b) Guidance parameters}} \\
MMaDA, free fit & 2.00 & 1.45 & 1.51 & 2.21 \\
MMaDA, projection & 1.14 & 1.26 & 1.51 & 2.20 \\
aMUSEd, free fit & 0.91 & 1.11 & 1.45 & 1.89 \\
aMUSEd, projection & 0.75 & 1.05 & 1.44 & 1.91 \\
\midrule
\multicolumn{5}{@{}l}{\textbf{(c) Power-form / free-fit gain ratio}} \\
MMaDA & \shortstack[l]{$0.95$\\$[0.86,1.05]$} & \shortstack[l]{$0.85$\\$[0.80,0.90]$} & \shortstack[l]{$0.58$\\$[0.50,0.66]$} & \shortstack[l]{$-0.44$\\$[-0.65,-0.27]$} \\
aMUSEd & \shortstack[l]{$1.58$\\$[1.28,2.11]$} & \shortstack[l]{$1.08$\\$[0.96,1.28]$} & \shortstack[l]{$0.66$\\$[0.60,0.73]$} & \shortstack[l]{$-0.11$\\$[-0.24,0.01]$} \\
\bottomrule
\end{tabular}
\par\smallskip\footnotesize\raggedright
Both models use 2,048 training and 2,048 test draws per state. We report
pointwise intervals and apply Bonferroni correction within each family of three
gain tests. The original ratios were 0.90, 0.80, 0.56 and $-0.44$ on MMaDA and
1.26, 0.88, 0.65 and $-0.11$ on aMUSEd. Refitting with a common solver gives
(c) and leaves the gain-test decisions unchanged. On both models the power form recovers at least half
the free-fit gain at 1\% and 4\% and loses significantly to it at 33\%.
The projection recovers at least 90\% at 1\% and 4\% and half at 33\%.
With 32,768 training draws on MMaDA, the free fit gives $1.54\ [1.22,1.88]$ at 1\%
and $1.29\ [1.12,1.49]$ at 4\%. The first nine steps of MMaDA's nominal
schedule each commit at most 12.3\% of the remaining positions and account
for 423 of 917 non-final commits (46.1\%).
\end{table}

\subsection{Why guidance estimates depend on arithmetic and fitting}
\label{app:coefficient-checks}
For \textsc{Cond} with $s=1$, $w=3.5$ and $\tau=0.3$, Proposition~\ref{prop:cond}
predicts $w'=21/26\approx0.8077$. We test this limit by making Gumbel top-1
selection increasingly sparse, keeping the model logits fixed
(Table~\ref{tab:precision-controls}).

\begin{table}[!b]
\centering\footnotesize
\caption{\textbf{How numerical precision and fitting affect guidance estimates.}
For MMaDA-8B conditional scores at $w=3.5$ and $\tau=0.3$, the prediction is
$w'=21/26\approx0.8077$. Shared fits use one parameter pair per state.
Intervals are 95\% prompt bootstraps. For the 1\% BF16 row, the original solver
gave $2.04\ [1.72,2.35]$ on the same draws (Appendix~\ref{app:projection}).}
\label{tab:precision-controls}
\renewcommand{\arraystretch}{1.12}
\setlength{\tabcolsep}{3pt}
\begin{tabular}{@{}>{\raggedright\arraybackslash}p{.33\linewidth}>{\raggedright\arraybackslash}p{.23\linewidth}>{\raggedright\arraybackslash}p{.38\linewidth}@{}}
\toprule
Samples and CFG arithmetic & Fitted parameters & Estimate / reference \\
\midrule
\multicolumn{3}{@{}l}{\emph{Guidance fitted to selected values}} \\
Sparsest top-1 replay, FP64 & Shared across positions & $0.8104\ [0.8042,0.8164]$ \\
Sparse top-1 selection, BF16 & Shared across positions & Approaches target projection $1.11$ \\
1\% selected, BF16 & Per position, 32,768 training draws & $1.54\ [1.22,1.88]$ \\
\addlinespace
\multicolumn{3}{@{}l}{\emph{Estimation bias under direct sampling}} \\
Direct BF16 power-form samples & Separate at each position & $+0.46$ bias against own projection \\
\bottomrule
\end{tabular}
\end{table}

\paragraph{Same logits, different CFG arithmetic.}
We reserved four of 32 MMaDA prompts for reproducibility checks and averaged
two states per remaining prompt before a paired bootstrap. We drew independent
candidates for $R\in\{1,4,16,64\}$ copies of each position and kept one winner.
Each state supplied 65,536 training and 16,384 test draws for a shared fit.

Increasing $R$ from 1 to 64 moved the FP64 guidance estimate from 0.8422 to
0.8104. The BF16 estimate moved from 1.1817 to $1.1126\ [1.0311,1.1966]$.
Projecting the BF16 power form into the same family gives 1.1141, weighting
each position by its limiting mass $\sum_x q_i(x)h_i(x)^{1/\tau}$.
The final estimate differs from this target by $-0.0015\ [-0.0088,0.0056]$.
Both arithmetic paths use the same BF16 model outputs.

With $d=z_c-z_u$, let $\bar z=z_c+wd+\varepsilon$ denote rounded CFG logits.
Let $\eta$ and $\xi$ be the rounding errors in log probabilities
relative to $\log\operatorname{softmax}(\bar z)$ and
$\log\operatorname{softmax}(z_c)$, respectively. For a constant $C$ per position,
\[
\log q_{\mathrm{native}}+\frac{\log h_{\mathrm{native}}}{\tau}
=\frac{1+\tau}{\tau}\bigl[\bar z+(w'-w)d\bigr]
-\frac{\varepsilon}{\tau}+\eta+\frac{\xi}{\tau}+C.
\]
Token-dependent rounding terms can persist under arbitrarily sparse
selection and need not be absorbed by a change of temperature or guidance.

\paragraph{Estimation bias.}
In native BF16 top-1 sampling on 32 prompts, fitting both parameters per
position gave $1.5047\ [1.2361,1.7868]$. Sharing guidance within each prompt
but fitting temperature per position gave $0.7320\ [0.5957,0.8716]$, and
$0.7061\ [0.6344,0.7782]$ on 96 more prompts in a different environment.
Neither estimate establishes the ideal coefficient.

To measure bias directly, we sampled the BF16 power-form target eight times
on four fixed prompts at the original per-position sample counts. Relative
to each estimator's own projection, biases were $0.4562\ [0.3131,0.5993]$
and $-0.0045\ [-0.0100,0.0010]$, respectively. These $t_7$ intervals cover
only Monte Carlo variation on those prompts.

\subsection{Accuracy of the fixed threshold}
\label{app:threshold}\label{app:gate-quadrature}

\paragraph{Monte Carlo checks.}
At $g=4$ and 10 we sampled 20 aMUSEd-256 states per step ($T=12$, $s=1$, $r=6$).
Steps 0, 5 and 10 commit $3/256$, $22/203$ and $33/66$ positions at
$\tau=12$, 6.545 and 1.091. At eight evenly spaced masked positions per state,
we estimated the competing threshold from 2,048 candidate and Gumbel draws,
integrated over the focal token and noise, and averaged TV over positions and
states. At step 10, the two power-form errors were 0.2176 and 0.1739, versus
0.00572 and 0.00557 for the finite gate. TV between estimates from the two
halves of the draws was 0.00099 and 0.00092.

We measure TV for one value conditional on selection. Theorem~8 of \citet{demystifying}
bounds joint TV for ordered positions and values under ranking and their moment
sampler. At aMUSEd's first step ($|\mathcal V|=8192$), $x=k^2|\mathcal V|^{1/\tau}/m=0.0745$
gives $5\sqrt{x}(1+\sqrt{\log^+(1/x)})=3.56$, above the maximum TV of one.

On MMaDA the largest mean finite-gate error occurs at the nearly greedy
released noise (Table~\ref{tab:rb-threshold}). On LaViDa-O, using the
sampling temperature for scoring instead of temperature one would raise
the mean error to 0.023--0.060. On the full Meissonic panel the mean estimate
stays below 0.0016, with at most about 12\% of positions committed.

\begin{table}[H]
\centering\footnotesize
\caption{\textbf{Fixed-threshold approximation at denser commits.} Mean total variation between each
approximation and Monte Carlo estimates of the committed-value distribution (2,048 repetitions),
by committed fraction. MMaDA uses 64 states of step 8 with forced fractions, and LaViDa-O 16
random-position trajectories at $s=0.8$. The last column is the Monte Carlo split-half
disagreement.}
\label{tab:rb-threshold}
\setlength{\tabcolsep}{4pt}
\renewcommand{\arraystretch}{1.02}
\begin{tabular}{@{}lrrrr@{}}
\toprule
Model and noise & Committed & Power form & Finite gate & Monte Carlo \\
\midrule
MMaDA, $\tau=0.3$ ($r\approx16$) & $4\%$ & $0.013$ & $0.0012$ & $0.0001$ \\
 & $12\%$ & $0.092$ & $0.0027$ & $0.0006$ \\
 & $33\%$ & $0.386$ & $0.0039$ & $0.0010$ \\
 & $50\%$ & $0.562$ & $0.0029$ & $0.0009$ \\
\addlinespace
MMaDA, $r=1$ (released) & $4\%$ & $0.017$ & $0.0050$ & $0.0005$ \\
 & $12\%$ & $0.129$ & $0.0146$ & $0.0012$ \\
 & $33\%$ & $0.531$ & $0.0304$ & $0.0024$ \\
 & $50\%$ & $0.733$ & $0.0240$ & $0.0019$ \\
\addlinespace
LaViDa-O, $a=1.5$ & $0.7\%$ & $0.0011$ & $0.00004$ & $0.00001$ \\
 & $1.1\%$ & $0.0016$ & $0.00004$ & $0.00001$ \\
 & $2.2\%$ & $0.0034$ & $0.00004$ & $0.00002$ \\
 & $6.7\%$ & $0.0114$ & $0.00007$ & $0.00003$ \\
 & $18.2\%$ & $0.0363$ & $0.00014$ & $0.00009$ \\
 & $44.5\%$ & $0.1385$ & $0.00041$ & $0.00025$ \\
\bottomrule
\end{tabular}
\end{table}

\paragraph{Variation across positions.}
To measure the spread behind these means, we integrate over the competing
thresholds in Eq.~\eqref{eq:gate-derivation}. For $k<m$, position $j$ has
probability $p_j(t)=\sum_x q_j(x)f_t(h_j(x))$ of exceeding score $t$.
The $k$th largest competing score $W_{i,k}$ is at most $t$ when fewer than $k$
competitors exceed $t$. This is the order sampling argument of
\citet{rosen2001order}. The count is a sum of independent Bernoulli variables
with probabilities $p_j(t)$, $j\ne i$. We compute its distribution by dynamic
programming, keeping only counts below $k$.

Let $F_i$ be the distribution of $W_{i,k}$ and
$b_i^t(x)=q_i(x)f_t(h_i(x))/p_i(t)$. Given that $i$ is committed, the threshold
has distribution $\omega_i(dt)=p_i(t)\,dF_i(t)/\int p_i(u)\,dF_i(u)$.
Thus the exact committed-value distribution $b_i$ is a mixture. Convexity of
total variation gives a bound for the fixed threshold $t_0=\log\theta$,
\[
 b_i=\int b_i^t\,\omega_i(dt),\qquad
 \operatorname{TV}(b_i,b_i^{t_0})
 \leq \int \operatorname{TV}(b_i^t,b_i^{t_0})\,\omega_i(dt).
\]
We estimate both sides by numerical quadrature, assigning the probability
mass of each grid interval equally to its two Gauss--Legendre nodes.
Doubling the grid on a subset of states changed individual TV estimates
by at most $1.7\times10^{-4}$. The inequality applies to the integrals.
The numerical estimates still have quadrature error.

We use eight evenly spaced positions per state. We test ten MMaDA settings
on all 64 states, including native counts at both noise levels. For 12 LaViDa-O
and ten Meissonic settings we take the first four states per setting.
Mean TV differs from Monte Carlo on the same positions by less than 0.00018
in every setting. At the MMaDA step and fraction in Table~\ref{tab:gate-quadrature},
raising $\tau$ to 0.3 cuts maximum TV from 0.411 to 0.028.

\begin{table}[H]
\centering\small
\caption{\textbf{Variation in finite-gate error.} Each row shows the setting
with the largest mean TV for that model in the quadrature check. The last
column averages the bound over the same positions.}
\label{tab:gate-quadrature}
\begin{tabular}{@{}llrrrrr@{}}
\toprule
Model & Setting & Mean & Median & 90th pct. & Max & Mean bound \\
\midrule
MMaDA & Step 8, $r=1$, 33\% & 0.03039 & 0.01365 & 0.07578 & 0.41099 & 0.04179 \\
LaViDa-O & Step 30, $a=1.5$ & 0.00042 & 0.00045 & 0.00062 & 0.00080 & 0.00645 \\
Meissonic & Step 56, $r=1$ & 0.00203 & 0.00039 & 0.00433 & 0.01648 & 0.00648 \\
\bottomrule
\end{tabular}
\end{table}

\section{Tests of the temperature rule}
\label{app:ladders}

\subsection{Temperature sweeps}
\label{app:v30m}\label{app:v31l}
At each temperature, intervals account for the number of ranking
multipliers tested. On Meissonic and MMaDA, the L2 criterion requires
no significant gain at $s^\star$. It leaves open the size of an undetected gain.

\paragraph{aMUSEd-256.}
\label{app:amused-sweep}
We developed the rule at $g=4$ and 12 steps. Random positions gave 46.51 FID
at $s^\star=0.8$ and 52.17 at $s=1$. In the ranking sweeps, the best noise
multiplier rose from $r=2$ at $s=1.25$ (47.19 FID against 77.83 for random
positions) to $r=6$ at $s=1$ (46.18 against 51.87). On 2,000 new prompts at
$s=1$, with re-masking disabled, $r=6$ again gave the lowest FID among
$r\in\{0,2,6,16\}$ and beat random positions by $4.97\ [4.20,5.91]$.
At $s=0.8$, random positions met all four prespecified non-inferiority
margins (Appendix~\ref{app:calibration}).

\paragraph{Meissonic-1024.}
At $g=3$ and 64 steps, random positions gave development FID$_{500}$ of
98.03, 92.51 and 96.77 at $s=0.8$, 1.0 and 1.2. On 700 new COCO prompts,
raising $s$ from 1.0 to 1.4 increased random-position FID from 71.05 to
103.52. At $s=1.0$, ranking with $r=1$, 3 and 9 worsened FID by 26.02,
10.22 and 3.30. At $s=1.4$, the same settings improved it by 19.72,
$33.16\ [30.14,37.69]$ and 25.38. All eight settings shared each prompt's
seed and GPU. We used 98.33\% intervals for the three comparisons at each temperature.

\paragraph{LaViDa-O.}
After the $s=0.8$ guidance sweep (Appendix~\ref{app:guidance-ladders}),
we prespecified tests at lower and higher temperatures. We reused the 241
GenEval prompts, two seeds per prompt and random-position outputs at $s=0.8$
(32 steps, $1024\times1024$). At $w=4$, random positions achieved their best
CLIP-H (0.3810) at $s=0.8$ among eight temperatures from 0.25 to 2.0.
No lower temperature significantly improved on $s=0.8$ at $w=4$ or 1.
Our rule selected the first tested temperature at least twice $s^\star$,
here 1.6. At this temperature the 99\% intervals for CLIP-H gains were
above zero for all five multipliers $a\in\{0.5,1.5,3,5,15\}$.
The largest gain, $0.0475\ [0.0414,0.0537]$ at $a=1.5$, was indistinguishable
from that at $a=3$. The release draws ranking noise in BF16, giving
$-\infty$ at 0.2\% of eligible positions per step.

\subsection{Why guidance cannot stand in for temperature}
\label{app:guidance-ladders}\label{app:v30l}\label{app:v30n}
A guidance sweep need not cross the temperature optimum
(Appendix~\ref{app:model}). Three tests illustrate the problem.
On aMUSEd-256 at $s=1$, we initially expected random positions to win from
their best guidance $g=4$ upward. Ranking still led by 3.70 FID at 4, the
difference was unresolved at 6.5, and random positions led at 8, 10 and 12.
On LaViDa-O, we predicted a ranking gain below the best guidance $w=4$.
No multiplier improved CLIP-H significantly at $w=1,2,4$ or 8 after
correction for five multipliers. On Meissonic at the released $g=9$,
we expected a significant ranking gain at $s=1.4$. The largest estimate
was $0.02\ [-3.60,1.80]$ FID at $r=3$ (98.33\% interval).
On the same prompts and seeds as the $g=3$ sweep, heating
from 1.0 to 1.4 now changed random-position FID by just
$0.10\ [-2.48,1.79]$.

\paragraph{Other limits.}
\label{app:prospective}
At higher guidance, the best settings used weaker ranking on H-MaskGIT-B,
H-MaskGIT-S and Meissonic (CLIP). On H-MaskGIT-S the predicted change
of winner near the best guidance did not occur. MaskBit's best guidance was at the upper
edge of the grid, and changes on aMUSEd-512 fell below the prespecified
CLIP-B threshold of 0.001. Two prospective tests on H-MaskGIT-S also failed
to predict how step count modifies the ranking gain. Swapping schedules
left the best noise sets overlapping, and both intervals for the
step-count by temperature interaction included zero.

\subsection{MMaDA-8B}
\label{app:v32}\label{app:v32-quota}\label{app:d-value}\label{app:c-predict}
\label{app:v33}\label{app:v34}\label{app:symtune}
We fixed the predictions before any MMaDA confidence-ranking, temperature
or FID results. An earlier CLIP-B study on a different checkpoint had
compared Halton and random positions only. We ran
\texttt{Gen-Verse/MMaDA-8B-MixCoT} in BF16 at 512 pixels, $w=3.5$ and
15 steps (Table~\ref{tab:models}).

\paragraph{Temperature selection and commit counts.}
On 700 COCO prompts we first evaluated random positions at seven temperatures
from 0.5 to 1.7. The prespecified rule selected $s^\star=1$ (FID 74.03) and
the first hotter setting at least 10 FID worse, $s=1.4$ (89.72). We then tested
$r\in\{1,16,256,4096\}$ with each prompt's seed and GPU fixed. The 98.75\%
intervals account for these four comparisons at each temperature, leaving
the choice of temperatures on these same prompts unadjusted. At $s^\star$,
they allow up to 2.03 FID of benefit. With random positions already the
weakest ranking, the strength prediction L3 could not fail in this design.

BF16 ties can change the number of commits. Before viewing or scoring any
image, we raised the permitted deviation from 8 to 64 tokens after observing
a deviation of 10, then regenerated the sweep with the same seeds. The
conclusion held on the 672 prompts within the original limit and on 700
further prompts with exact counts (Table~\ref{tab:mmada-main}). In the latter
test we broke ties with an independent random key and retained the release's
re-masking policy. We restarted all settings after an incorrect check for
re-masking stopped the first run before evaluation.

\begin{table}[H]
\centering\footnotesize
\caption{\textbf{The temperature reversal with and without ranking on MMaDA-8B.}
Gains are relative to random positions drawing proposal values at the same
temperature. The last two rows share 700 new prompts and seeds. The first two
use the original 700 prompts.}
\label{tab:mmada-main}
\setlength{\tabcolsep}{3pt}
\begin{tabular}{@{}llrr@{}}
\toprule
Commit counts & Sampler & FID gain at $s=1$ & FID gain at $s=1.4$ \\
\midrule
Native & Ranking, $r=1$ & $-14.12\ [-18.38,-11.95]$ & $+6.51\ [1.62,9.65]$ \\
Native & Ranking, $r=16$ & $-6.12\ [-10.10,-4.14]$ & $+16.37\ [12.02,19.24]$ \\
Exact & Ranking, $r=16$ & $-5.11\ [-8.66,-3.36]$ & $+17.88\ [14.54,21.66]$ \\
Exact & Finite-gate values, $r=16$ & $-4.51\ [-6.07,-1.28]$ & $+16.26\ [12.86,19.24]$ \\
\bottomrule
\end{tabular}
\par\smallskip
\begin{minipage}{\linewidth}\footnotesize
Ranking gains have basic intervals at 98.75\% (native) or 97.5\%
(exact counts). Value-only gains have 95\% percentile intervals.
Against ranking at $r=16$ with exact counts, the value-only sampler
gained $+0.60\ [-1.62,2.66]$ FID at $s=1$ and
$-1.61\ [-3.71,0.67]$ at $s=1.4$.
\end{minipage}
\end{table}

\paragraph{Prediction at an unseen temperature.}
At $s=1.6$ we fixed the entropy-matched temperatures and criteria before
generation, then read predicted gains from the random-position curve on
the same 256 new prompts (Table~\ref{tab:c-predict}). Both primary gains had
the predicted sign, but their residual intervals failed the precision
criterion. The prediction overstated gains under weak ranking, especially at
$r=4096$, where even the sign of the point estimate changed. A post hoc
fit of $\mathrm{FID}(n)=\mathrm{FID}_\infty+a/n$ on feature subsets moved
residuals by at most 0.9 FID \citep{fidinf}.

\begin{table}[H]
\centering\footnotesize
\caption{\textbf{Predicting FID gains over random positions at $s=1.6$ on MMaDA-8B.}
For 256 new prompts at $w=3.5$ and exact commit counts, we predict the gain
by evaluating the random-position curve at the matched temperature
$s_{\mathrm{eq}}$. Residuals are observed minus predicted gains.
Paired-prompt bootstrap intervals are 97.5\% basic for observed gains and
95\% percentile for residuals.}
\label{tab:c-predict}
\setlength{\tabcolsep}{3pt}
\begin{tabular}{@{}lllllr@{}}
\toprule
Noise & Role & $s_{\mathrm{eq}}$ & \shortstack[l]{Predicted\\FID gain} & \shortstack[l]{Observed\\FID gain} & Residual \\
\midrule
$r{=}1$ & secondary & $0.83$ & $+34.25$ & $+32.44\ [24.63,39.30]$ & $-1.80\ [-4.92,3.18]$ \\
$r{=}16$ & main & $0.99$ & $+33.89$ & $+36.65\ [31.24,45.46]$ & $+2.75\ [-2.44,6.86]$ \\
$r{=}256$ & main & $1.18$ & $+31.70$ & $+23.97\ [18.98,32.98]$ & $-7.72\ [-13.74,-2.69]$ \\
$r{=}4096$ & secondary & $1.34$ & $+18.30$ & $-1.57\ [-8.78,6.56]$ & $-19.88\ [-25.23,-12.65]$ \\
\bottomrule
\end{tabular}
\par\smallskip
\begin{minipage}{\linewidth}\footnotesize
Random-position FID was 129.7, 130.1, 132.6, 150.7 and 164.0 at
$s=0.8$, 1, 1.2, 1.4 and 1.6. We required both main gains to have
the predicted sign and each residual interval to lie within $\pm5$ FID.
\end{minipage}
\end{table}

\paragraph{Strength selection and calibration.}
At $s=1.7$ we tested $r\in\{4,16,64,256,1024\}$ on 700 further prompts.
After computing the recommendations but before generation, we also predicted
that $r=4$ or 16 would win. Only this broader prediction held
(Table~\ref{tab:rule-strength}). Lowering the random baseline's temperature
from 1.7 to 1 on the same prompts reduced the gain at $r=16$ from
$51.77\ [47.74,57.35]$ to $1.46\ [-1.32,4.21]$ FID (97.5\% intervals).

On the first 1,400 evaluation prompts, $(s,r)=(1.4,16)$ gave no clear FID or CLIP-B gain over
random positions at $s=1$. CLIP-L improved by $0.0021\ [0.0005,0.0037]$.
We expanded the search on 200 of these prompts. On the other 1,200, the
two-sided 95\% interval for the FID gain was $[-2.85,0.15]$. Its upper
endpoint met the prespecified criterion of less than 2 FID.
Table~\ref{tab:collapse} also reports the one-sided 95\% upper limit.

\subsection{How much information does a single temperature lose?}
\label{app:gate-shape}
Even within a single step, the strength rule averages over positions with
different confidence. At the native commit fraction on MMaDA-8B, this
costs little under weak ranking ($r\geq64$). Under strong ranking
($r\leq16$), fitting a temperature at each position reduces the KL loss
severalfold (Table~\ref{tab:rb-gate-shape}). Under weak ranking, the close
fit at each measured state leaves open how well a single temperature can
summarize the entire trajectory (Table~\ref{tab:c-predict}).

\begin{table}[H]
\centering\footnotesize
\caption{\textbf{Information lost by one temperature per state.} KL divergence from the finite-gate
law of committed values to three temperature descriptions, in nats per committed token, on 32
MMaDA-8B states (step 8 of 15, confidence scores, $\tau=0.3\,r/16$). Intervals are 95\% bootstraps over
prompts. The native fraction is about 12\%. Forcing 12\% changed the
point estimates in the last column by less than 0.002. At 1\%, all three
losses were at most 0.0001.}
\label{tab:rb-gate-shape}
\setlength{\tabcolsep}{3pt}
\renewcommand{\arraystretch}{1.02}
\begin{tabular}{@{}lrlrl@{}}
\toprule
Committed & $r$ & \shortstack[l]{Temperature\\per position} & \shortstack{Temperature and\\guidance per position} & \shortstack[l]{One entropy-matched\\temperature per state} \\
\midrule
native (12\%) & 1 & $0.0065\ [0.0036,0.0099]$ & $0.0032$ & $0.0443\ [0.0274,0.0631]$ \\
 & 4 & $0.0059\ [0.0033,0.0090]$ & $0.0029$ & $0.0415\ [0.0261,0.0588]$ \\
 & 16 & $0.0043\ [0.0025,0.0064]$ & $0.0023$ & $0.0306\ [0.0205,0.0417]$ \\
 & 64 & $0.0005\ [0.0004,0.0007]$ & $0.0004$ & $0.0023\ [0.0017,0.0030]$ \\
 & 256 & $0.0000\ [0.0000,0.0000]$ & $0.0000$ & $0.0000\ [0.0000,0.0000]$ \\
\addlinespace
forced (33\%) & 1 & $0.0630\ [0.0525,0.0740]$ & $0.0442$ & $0.2096\ [0.1849,0.2325]$ \\
 & 4 & $0.0598\ [0.0497,0.0703]$ & $0.0420$ & $0.1959\ [0.1720,0.2178]$ \\
 & 16 & $0.0454\ [0.0374,0.0537]$ & $0.0325$ & $0.1387\ [0.1208,0.1560]$ \\
 & 64 & $0.0066\ [0.0053,0.0080]$ & $0.0049$ & $0.0195\ [0.0160,0.0232]$ \\
 & 256 & $0.0001\ [0.0001,0.0001]$ & $0.0001$ & $0.0002\ [0.0002,0.0002]$ \\
\bottomrule
\end{tabular}
\end{table}

\subsection{Choosing where to start a strength search}
\label{app:strength-sweeps}
We fixed both recommendations before generation on MMaDA at $s=1.7$ and in
the four 12-strength aMUSEd sweeps. In all five the finite-gate pick was at
least as close to the best tested strength in grid steps as the power-form pick.
Across ten sweeps the temperature assigned to the best strength ranged from
0.05 below to 0.39 above $s^\star$ (Table~\ref{tab:rb-sweeps}).

\begin{table}[H]
\centering\footnotesize
\caption{\textbf{Strength recommendations and a local search on all ten sweeps.} Offset
is the finite-gate temperature assigned to the best noise minus $s^\star$.
Gaps are excess FID over the best tested strength, with 95\% intervals
($^\dagger$97.5\%) where available. Search counts evaluations from the
finite-gate pick. The last two searches ($^\S$) were prospective and
the others retrospective.}
\label{tab:rb-sweeps}
\setlength{\tabcolsep}{2pt}
\renewcommand{\arraystretch}{1.05}
\begin{tabular}{@{}lcrllc@{}}
\toprule
Sweep (size) & Best & Offset & Finite-gate pick and gap & Power-form pick and gap & Search \\
\midrule
MMaDA, $s=1.7$ (5) & $16$ & $+0.050$ & 4: $+1.22\ [-1.21,4.40]^\dagger$ & 256: $+17.67\ [13.81,20.97]^\dagger$ & 3 \\
Meissonic, $s=1.4$ (3) & $3$ & $+0.130$ & 1: $+13.43$ & 9: $+7.78$ & 3 \\
Meissonic, $s=1.4$  (5) & $3$ & $+0.130$ & 2: $+2.92\ [1.43,4.96]$ & 5: $+1.54\ [-0.32,3.25]$ & 4 \\
aMUSEd, $s=1.0$ (3) & $6$ & $+0.033$ & 6: best & 6: best & 2 \\
aMUSEd, $s=1.25$ (3) & $2$ & $+0.066$ & 1: $+0.52$ & 2: best & 3 \\
aMUSEd, $s=1.1$ (12) & $3$ & $+0.024$ & 3: best & 4: $+0.38\ [-0.73,1.43]$ & 3 \\
aMUSEd, $s=1.5$ (12) & $0.25$ & $-0.053$ & 0.5: $+0.65\ [-0.66,1.81]$ & 1.5: $+0.73\ [-0.58,2.09]$ & 4 \\
LaViDa-O, $s=1.6$ (8) & $3$ & $+0.393$ & 0.5: $+17.67\ [14.65,20.38]$ & 1.5: $+5.49\ [3.86,8.01]$ & 7 \\
aMUSEd$^\S$, $s=1.2$ (12) & $2$ & $+0.039$ & 1.5: $+0.69\ [-0.36,1.76]$ & 3: $+1.03\ [-0.12,2.07]$ & 4 \\
aMUSEd$^\S$, $s=1.4$ (12) & $1$ & $+0.043$ & 0.75: $+0.83\ [-0.25,2.14]$ & 1.5: $+0.44\ [-0.76,1.78]$ & 4 \\
\bottomrule
\end{tabular}
\end{table}

\paragraph{The largest miss.}
On LaViDa-O, both averaging over steps and the coarse temperature grid
could explain the error. After the sweep we examined 24 random-position
states ($s=1.6$, eight prompts at steps 0, 15 and 30). At the best tested
$a=3$, stepwise temperatures were 1.05, 0.99 and 1.00, close to the finer
random-position optimum of 0.95. The recommended $a=0.5$ gave 0.40, 0.43
and 0.77. The run summary assigned 1.19 and 0.82, respectively, favoring
$a=0.5$ on the original grid with $s^\star=0.8$.

\paragraph{Testing the recommendation and the search separately.}
On aMUSEd-256 at $g=4$ and 12 steps, we first used probes on 80 earlier
prompts to recommend strengths at \mbox{$s=1.1$} and 1.5. Each sweep used 1,000
prompts and two draws per prompt, with
$r\in\{0.125,0.25,0.5,0.75,1,1.5,2,\allowbreak 3,4,6,9,12\}$.
We predicted that no stronger ranking would beat the finite-gate pick.
This held at 1.1 but failed at 1.5, where $r=0.25$ beat even the best
setting with $r\geq0.5$ by an estimated $0.30\ [-1.03,1.49]$ FID.

After inspecting the first eight sweeps, we designed a local search.
It evaluates the recommended multiplier and its neighbors, then moves
toward lower FID until FID stops improving. We fixed the probes, picks,
search and criteria before generating images at $s=1.2$ and 1.4. At
both temperatures, the search found the best tested strength in four
evaluations, meeting both criteria (a 95\% interval for the gap that
includes zero and at most four evaluations).

Replaying the search from every starting point on the four 12-strength
sweeps gave a mean cost of 5.6 evaluations for a random start, with 75\%
ending at the best strength. The power-form start took 4.25 evaluations
and found the best in three sweeps. The finite-gate start took 3.75 and
found it in all four. Sampling the same number of strengths at random
without local search would include the best in 31\% of cases.

\section{Guidance controls in complete generation}
\label{app:elambda}\label{app:elambda1}\label{app:elambda2}\label{app:elambda3}\label{app:elambda4}

\paragraph{Common design.}
Each aMUSEd-256 test in Table~\ref{tab:cross} used two fresh draws for
each of 2,000 previously studied COCO prompts. We disabled re-masking
and used the cosine schedule ($T=12$, $s=1$, $r=6$), with realized
counts within three tokens per step of the scheduled counts. At
non-final steps, $\tau_t=2r(1-t/(T-1))$. The power form gives
\[
s'_t=s\tau_t/(1+\tau_t),\qquad
g'_t=1+(g-1)\tau_t/(1+\tau_t).
\]
\textsc{Rand+T} uses $s'_t$ at the original guidance,
\textsc{Rand+T+G} uses both $s'_t$ and $g'_t$, and
\textsc{Conf+G} ranks by confidence at $s$ and $g'_t$. All three use
the original proposal at the final step.

\paragraph{Do matching local laws predict equivalent runs?}
Under the power form, \textsc{Cond}, \textsc{Conf+G} and
\textsc{Rand+T+G} share the same per-position value law
(Propositions~\ref{prop:coords} and~\ref{prop:cond}).
We tested equivalence within $\pm1$ FID for both adjacent pairs and
within $\pm0.001$ CLIP-B for the first pair, at both $g=4$ and 10.
Both FID tests failed at $g=10$. \textsc{Cond} trailed \textsc{Conf+G}
by $2.53\ [1.66,3.45]$ FID, and \textsc{Conf+G} trailed
\textsc{Rand+T+G} by $0.86\ [0.03,1.79]$. The prediction that
\textsc{Cond} would beat \textsc{Conf} held in this run
($4.78\ [3.90,5.78]$ FID).

\paragraph{Temperature controls.}
At $g=10$, the best fixed-guidance random-position sampler among
\textsc{Rand+T} and $s\in\{0.45,0.6,0.75,0.9,1\}$ reached 52.74 FID
at $s=0.9$. Both \textsc{Cond} and \textsc{Rand+T+G} beat it in this
separate test (Table~\ref{tab:cross}b). The latter reduced within-prompt
LPIPS from 0.592 to 0.584. Replacing the power form by finite-gate draws
at random positions changed FID by $+0.02\ [-0.77,0.84]$ for confidence
scores and $-0.15\ [-0.91,0.50]$ for conditional scores.
Below the best tested guidance for random positions ($g=4$), we expected
\textsc{Conf} to outperform \textsc{Rand+T}. At $g=1.25$, 2 and 3,
all three FID point estimates favored \textsc{Rand+T}, with intervals
spanning zero (Table~\ref{tab:cross}a).

\paragraph{Does the shape of the schedule matter?}
\label{app:schedule-controls}
At $g=10$ we compared the predicted guidance schedule (9.31 to 5.70)
with two alternatives at the same non-final mean of 8.39. All three
used random positions and the same temperature schedule. In this
prespecified comparison on 2,000 prompts with two draws each, the
predicted schedule improved FID by $2.80\ [1.80,3.75]$ over constant
guidance at the mean and by $1.25\ [0.42,2.07]$ over linear decay
from 9.31 to 7.46 (97.5\% intervals). Allowing a different mean changed
the comparison. On 512 development prompts, constant $g=4$ beat the
predicted schedule by 8.62 FID (Table~\ref{tab:guidance-control}).

\begin{table}[H]
\centering\scriptsize
\caption{\textbf{Constant guidance on aMUSEd-256 at matched temperatures.}
We kept the temperature schedule, counts, seeds and device of
\textsc{Rand+T+G} on 512 development prompts with two draws each,
using constant guidance even at the final step. Positive FID gains
and CLIP differences favor constant guidance. FID gains are point
estimates. CLIP and within-prompt LPIPS differences have unadjusted
95\% paired-prompt percentile intervals.}
\label{tab:guidance-control}
\setlength{\tabcolsep}{3pt}
\begin{tabular}{@{}lrlll@{}}
\toprule
Constant guidance & FID$_{1024}$ gain & $\Delta$CLIP-B & $\Delta$CLIP-L & $\Delta$LPIPS \\
\midrule
$g{=}3$ & $+7.90$ & $-0.0010\ [-0.0027,0.0007]$ & $-0.0036\ [-0.0057,-0.0016]$ & $+0.0084\ [0.0025,0.0144]$ \\
$g{=}4$ & $+8.62$ & $+0.0019\ [0.0003,0.0034]$ & $+0.0015\ [-0.0004,0.0035]$ & $-0.0039\ [-0.0094,0.0017]$ \\
$g{=}6$ & $+5.34$ & $+0.0027\ [0.0013,0.0042]$ & $+0.0029\ [0.0011,0.0047]$ & $-0.0079\ [-0.0125,-0.0033]$ \\
$g{=}8$ & $+1.79$ & $0.0000\ [-0.0014,0.0014]$ & $+0.0006\ [-0.0010,0.0023]$ & $-0.0017\ [-0.0057,0.0023]$ \\
\bottomrule
\end{tabular}
\par\smallskip
\begin{minipage}{\linewidth}\footnotesize
The prespecified rule selected $g=4$ with or without the alignment
constraint. Restoring $g=10$ at the last step worsened FID by
2.2--5.3 for every tested constant setting.
\end{minipage}
\end{table}

\paragraph{Does the effect generalize across models?}
\label{app:cm}\label{app:coord-confirm}
On Meissonic, we required both interventions in
Table~\ref{tab:coord-confirm} to hurt FID at $g=1.5$ and help at $g=9$.
All four contrasts had to be significant. The point estimates had the
predicted signs, but two intervals included zero, so the test failed. Both prespecified secondary interactions were positive.

After observing lower image contrast under conditional scoring on
Meissonic, we specified two tests on MMaDA. From $w=1$ to 7, the
\textsc{Cond} advantage over \textsc{Conf} was predicted to increase
for FID and the difference in image contrast to decrease. Only the
contrast criterion held. FID for \textsc{Conf} was still falling at
$w=7$, the highest guidance tested.

\begin{table}[H]
\centering\scriptsize
\caption{\textbf{Guidance effects on two further models.}
FID gains favor the first arm. Other differences subtract the second
arm from the first. Interactions compare high minus low guidance.
Paired basic bootstrap intervals keep both seeds of a prompt together.
Coverage is 95\% except for MMaDA interactions (97.5\%). Both models use $s=1$.
Meissonic uses 1,024 prompts, 64 steps and $r=3$.
For MMaDA, we used new seeds for 412 prompts from an earlier study of commit
schedules (15 steps, $r=16$, exact commit counts).
Image contrast is the standard deviation of pixel brightness.}
\label{tab:coord-confirm}\label{tab:cm}
\setlength{\tabcolsep}{3pt}
\begin{tabular}{@{}lllll@{}}
\toprule
\multicolumn{5}{@{}l}{Meissonic-1024} \\
Comparison & Guidance & \shortstack[l]{Predicted\\gain sign} & FID$_{2048}$ gain & $\Delta$CLIP-B \\
\midrule
\textsc{Cond} vs \textsc{Conf} & 1.5 & $-$ & $-0.72\ [-1.86,0.34]$ & $-0.0022\ [-0.0032,-0.0013]$ \\
\textsc{Rand+T+G} vs \textsc{Rand+T} & 1.5 & $-$ & $-1.90\ [-2.98,-0.80]$ & $-0.0014\ [-0.0023,-0.0005]$ \\
\textsc{Cond} vs \textsc{Conf} & 9 & $+$ & $+2.45\ [1.25,3.82]$ & $+0.0004\ [-0.0004,0.0013]$ \\
\textsc{Rand+T+G} vs \textsc{Rand+T} & 9 & $+$ & $+0.95\ [-0.29,2.05]$ & $-0.0002\ [-0.0010,0.0006]$ \\
\addlinespace
\multicolumn{5}{@{}l}{\emph{Secondary interactions: guidance 9 minus 1.5}} \\
\textsc{Cond} vs \textsc{Conf} & 9 minus 1.5 & $+$ & $+3.17\ [1.62,4.98]$ & \\
\textsc{Rand+T+G} vs \textsc{Rand+T} & 9 minus 1.5 & $+$ & $+2.86\ [1.19,4.35]$ & \\
\bottomrule
\end{tabular}
\par\smallskip
\begin{tabular}{@{}lllll@{}}
\toprule
\multicolumn{5}{@{}l}{MMaDA-8B, \textsc{Cond} vs \textsc{Conf}} \\
Guidance & FID of \textsc{Conf} & FID$_{824}$ gain & $\Delta$image contrast & $\Delta$CLIP-B \\
\midrule
1 & 80.36 & $-1.94\ [-3.80,0.63]$ & $-0.0024\ [-0.0046,-0.0002]$ & $-0.0068\ [-0.0085,-0.0050]$ \\
3.5 & 78.97 & $-1.01\ [-3.32,0.95]$ & $-0.0042\ [-0.0065,-0.0020]$ & $-0.0023\ [-0.0038,-0.0007]$ \\
7 & 77.94 & $+0.06\ [-2.06,1.61]$ & $-0.0071\ [-0.0093,-0.0048]$ & $-0.0003\ [-0.0017,0.0010]$ \\
\addlinespace
\multicolumn{5}{@{}l}{\emph{Interaction: guidance 7 minus 1}} \\
7 minus 1 & & $+2.00\ [-1.87,4.60]$ & $-0.0047\ [-0.0082,-0.0011]$ & \\
\bottomrule
\end{tabular}
\end{table}

\section{Calibrated comparisons}
\label{app:calibration}

\subsection{Temperature selection and evaluation sets}
\label{app:tuning-ledger}\label{app:tost}
Figure~\ref{fig:lavida-teaser} fixes ranking and changes the baseline
(Table~\ref{tab:collapse-full}). aMUSEd and Meissonic use different COCO
panels for the two points. MMaDA reuses the ranked outputs on a development panel.

\begin{table}[H]
\centering\footnotesize
\caption{\textbf{FID gains in Figure~\ref{fig:lavida-teaser}.}
Positive gains favor ranking. Counts in parentheses are COCO prompts.
aMUSEd reuses 2,000 captions across eight seed blocks in its second evaluation.
At shared $s$, aMUSEd has no interval and Meissonic uses 98.33\%.
Both use 95\% with tuned random positions. Both MMaDA intervals use 97.5\%.}
\label{tab:collapse-full}
\setlength{\tabcolsep}{3pt}
\begin{tabular}{@{}lccrcr@{}}
\toprule
Model & Ranking $(s,r)$ & Shared $s$ & Gain & Tuned random $s$ & Gain \\
\midrule
aMUSEd $(g=4)$ & $(1,6)$ & 1 & $+4.81$ (2,000) & 0.8 & $-0.20$ ($8\times2{,}000$) \\
Meissonic $(g=3)$ & $(1.4,3)$ & 1.4 & $+33.16$ (700) & 1 & $-0.84$ (700) \\
MMaDA $(w=3.5)$ & $(1.7,16)$ & 1.7 & $+51.77$ (700) & 1 & $+1.46$ (same 700) \\
\bottomrule
\end{tabular}
\end{table}

Table~\ref{tab:tuning-ledger} gives the settings and pointwise intervals for Table~\ref{tab:collapse}.

\begin{table}[H]
\centering\footnotesize
\caption{\textbf{Settings and intervals for Table~\ref{tab:collapse}, in row order.}
Noise denotes $r$, $a$ or $\alpha$. The upper endpoint of the 90\% interval
for random FID minus ranking FID gives the one-sided 95\% limit.
The expanded MMaDA search uses a percentile interval. The aMUSEd FID is the mean over eight blocks.}
\label{tab:rb-calibrated}\label{tab:tuning-ledger}
\setlength{\tabcolsep}{3pt}
\begin{tabular}{@{}lrccll@{}}
\toprule
Comparison & Images/arm & Rank $(s,\text{noise})$ & Rand.\ $s$ & Rank FID & Gain, 90\% interval \\
\midrule
aMUSEd, $g=4$ & $8\times4{,}000$ & $(1,6)$ & 0.8 & 37.38 & $[-0.46,0.06]$ \\
Meissonic, $g=3$ & 700 & $(1.4,3)$ & 1 & 71.45 & $[-2.17,0.62]$ \\
Meissonic, $g=6$ & 10,000 & $(1.2,8)$ & 1 & 32.67 & $[-1.15,-0.51]$ \\
MMaDA, original & 1,400 & $(1.4,16)$ & 1 & 49.67 & $[-1.37,1.01]$ \\
\quad expanded menu & 1,200 & $(1.2,16)$ & 0.9 & 56.22 & $[-2.61,-0.08]$ \\
\quad second panel & 1,400 & $(1.4,16)$ & 1 & 51.25 & $[-2.92,-0.46]$ \\
LaViDa-O, original & 4,900 & $(1.6,3)$ & 0.8 & 30.20 & $[1.00,1.91]$ \\
\quad finer grid & 4,900 & $(1.6,3)$ & 0.95 & 30.20 & $[0.07,0.91]$ \\
\quad new prompts & 2,300 & $(1.6,3)$ & 0.95 & 36.70 & $[0.21,1.44]$ \\
MaskGIT, 8 steps & 50,000 & $(1.025,6)$ & 0.775 & 6.22 & $[0.25,0.41]$ \\
\quad 16 steps & 50,000 & $(1.15,6)$ & 0.9 & 5.47 & $[0.11,0.26]$ \\
\quad 32 steps & 50,000 & $(1.125,12)$ & 0.925 & 5.24 & $[0.07,0.22]$ \\
\bottomrule
\end{tabular}
\end{table}

\paragraph{How much did extra tuning help ranking?}
\label{app:cconf2}\label{app:native-check}\label{app:meisheld}\label{app:e1}
After ranking lost on aMUSEd and Meissonic we expanded its search, keeping
random positions fixed. On 1,000 aMUSEd prompts we searched $g\in\{2,4,7,10,13\}$
and $s$ from 0.4 to 1.6 at $r=1$, then $r$ from 2 to 16 at $s\in\{1,1.25\}$.
At $g=4$, moving from $(s,r)=(1.25,2)$ to $(1,6)$ cut the deficit from 1.06 FID
(median of 32 regenerations) to 0.20. The latter re-masked 36 tokens per image on average.

On Meissonic at $g=6$, six initial trials preceded a search over
$s\in\{1,1.2\}$ and $r\in\{2,4,8\}$. At $s=1.2$, raising $r$ from 2 to 8
cut the deficit from 7.71 to 0.83 FID. At $r=16$, $\mathrm{FID}_{500}$
rose by 4.3 and both CLIP scores fell. At $g=3$ we tested $r\in\{1,3,9\}$
at $s=1,1.4$ on 700 prompts. On 700 others previously used for MMaDA, the
chosen pair's gain fell from $+0.69$ to $-0.84$, meeting the prespecified upper
limit criterion of less than 2 FID.

\paragraph{Prompt reuse and grid resolution.}
For MMaDA we selected the original settings on 700 prompts (Appendix~\ref{app:v32}).
On the first 200 of 1,400 evaluation prompts we then searched $s\in\{1.2,1.4,1.6\}$
and $r\in\{8,16,32\}$ for ranking and $s\in\{0.8,0.9,1\}$ for random positions.
The remaining 1,200 prompts contribute to both estimates.

We retested the original settings on a second panel of 1,400 COCO captions.
No source image appears in the 700 prompts used to select these settings
or in the first 1,400 evaluation prompts. Our plan called for captions new to
the project. An audit identified 73 source images used in other MMaDA studies,
15 with identical captions. Four of the 73 appeared with different captions in
a separate tuning study. Runs we checked on other models shared 815 source
images with this panel. The 97.5\% interval for the FID gain on the second
panel was $[-3.44,-0.04]$.
On the 1,370 prompts with per-step deviations of at most eight tokens,
the gain was $-1.37\ [-3.30,-0.24]$ FID.

For LaViDa-O a separate sweep moved the random-position optimum from 0.8 to 0.95.
At 0.95 on 4,900 prompts the 95\% interval changed from $[0.01,1.04]$ to
$[-0.01,0.99]$ as bootstrap draws rose from 1,000 to 2,000. Table~\ref{tab:collapse}
also reports a fresh evaluation on 2,300 prompts.

\clearpage
\subsection{Class-conditional MaskGIT}
\label{app:maskgit}
MaskGIT-PyTorch \citep{maskgitpytorch} generates $256\times256$ ImageNet
images \citep{imagenet} with rounded arccos counts. At step $t=0,\ldots,T-1$,
$w_t=3t/(T-1)$ in Eq.~\eqref{eq:proposal} and $\tau_t=\alpha(1-t/(T-1))$.
FID uses the ImageNet training statistics released by \citet{haltonscheduler}
and the features of Appendix~\ref{app:protocol}. Validation-set references
give a different FID scale.

At each $T$, we searched $s=0.6,0.7,\ldots,1.0$ for both samplers and
$\alpha\in\{3,6,12\}$ for ranking (ten development images per class).
We extended the grid at boundary optima, then refined it at spacing 0.025 on new
seeds. Each evaluation used 50 fresh seeds per class for all 1,000 classes.
We resampled within classes (1,000 draws initially, 10,000 after refinement)
and used 98.75\% intervals to adjust for four step counts.
At 8, 16 and 32 steps, ranking gained $+0.26\ [0.14,0.38]$,
$+0.20\ [0.08,0.30]$ and $+0.25\ [0.13,0.36]$ FID initially, then
$+0.33\ [0.22,0.45]$, $+0.19\ [0.07,0.29]$ and $+0.14\ [0.04,0.26]$.
Table~\ref{tab:collapse} gives the refined 95\% intervals and
Table~\ref{tab:rb-fewstep} covers four steps.

\subsection{Equivalence on fresh seeds}
\label{app:tost-fixed}
For the two models with the narrowest earlier intervals, we prespecified
that each 90\% interval must fall inside $\pm1$ FID. All five passed, including
four small advantages for MaskGIT ranking (Table~\ref{tab:rb-tost-fixed}).

\begin{table}[H]
\centering\footnotesize
\caption{\textbf{FID gain from ranking on new seeds.} We used 16,000 images
per arm for aMUSEd and 50,000 per arm for each refined MaskGIT setting
(Appendix~\ref{app:maskgit}). Basic intervals use 2,000 paired bootstrap draws.}
\label{tab:rb-tost-fixed}
\setlength{\tabcolsep}{3pt}
\begin{tabular}{@{}lccrrr@{}}
\toprule
Model & Rank $(s,\text{noise})$ & Rand.\ $s$ & Gain & 90\% interval & 95\% interval \\
\midrule
aMUSEd, 12 steps & $(1,6)$ & 0.8 & $-0.32$ & $[-0.61,-0.05]$ & $[-0.66,0.01]$ \\
MaskGIT, 4 steps & $(0.65,12)$ & 0.575 & $+0.21$ & $[0.08,0.34]$ & $[0.05,0.37]$ \\
\quad 8 steps & $(1.025,6)$ & 0.775 & $+0.22$ & $[0.14,0.31]$ & $[0.13,0.32]$ \\
\quad 16 steps & $(1.15,6)$ & 0.9 & $+0.14$ & $[0.05,0.21]$ & $[0.04,0.22]$ \\
\quad 32 steps & $(1.125,12)$ & 0.925 & $+0.16$ & $[0.08,0.24]$ & $[0.07,0.26]$ \\
\bottomrule
\end{tabular}
\end{table}

On 1,000 aMUSEd development prompts at $g=4$, adding a local 0.025 grid for random
positions and a $5\times5$ grid for ranking left both picks unchanged (14 and 51 total
settings). Two fresh seed streams gave four images per caption. All 4,000 captions
were held out from tuning, though 3,974 had appeared in another sampler evaluation.
Repeating the comparison on 4,000 further captions with no previously used
COCO image IDs gave $-0.05$ FID (90\% interval $[-0.38,0.19]$, 95\%
$[-0.43,0.26]$) with the same sample size and bootstrap procedure.

\subsection{Few-step settings}
\label{app:fewstep}
On MMaDA, a post hoc noise match gave the largest estimated gain (2.96 FID).
On 1,400 held-out prompts the estimate fell to 0.89 and its interval included
zero (Table~\ref{tab:rb-fewstep}).

\begin{table}[H]
\centering\footnotesize
\caption{\textbf{Calibrated comparisons at few steps.} FID gains favor confidence ranking, with 95\%
intervals unless noted. Tuning and evaluation use separate prompts or seeds, except for the post hoc noise match.}
\label{tab:rb-fewstep}
\setlength{\tabcolsep}{4pt}
\renewcommand{\arraystretch}{1.05}
\begin{tabular}{@{}lll@{}}
\toprule
Model, steps & Comparison & FID gain [interval] \\
\midrule
aMUSEd, 4 & initial search & $-0.33\ [-1.68,1.08]$ \\
aMUSEd, 8 & ranking menu up to $r=6$ & $-0.13\ [-1.32,0.93]$ \\
aMUSEd, 8 & ranking menu extended to $r=12$ & $+0.36\ [-0.67,1.35]$ \\
MMaDA, 8 & initial search & $+1.34\ [-1.41,3.45]$ \\
MMaDA, 8 & noise-matched arm added after the result & $+2.96\ [0.19,4.90]$ \\
MMaDA, 8 & the same arm on 1,400 prompts held out from tuning & $+0.89\ [-0.72,2.46]$ \\
MaskGIT, 4 & first tuning round, 98.75\% & $+0.23\ [0.02,0.44]$ \\
MaskGIT, 4 & refined round, 98.75\% & $+0.17\ [-0.03,0.37]$ \\
\bottomrule
\end{tabular}
\end{table}

\subsection{Prompt alignment after tuning on FID}
\label{app:beyond-fid}
After FID calibration, CLIP-L favors ranking on Meissonic and random positions
on aMUSEd (Table~\ref{tab:rb-beyond}). On MMaDA it favors ranking at the original
settings on both panels, with an inconclusive result after the wider search.
On Meissonic's $g=3$ tuning panel the CLIP-L gain was $+0.6\ [-1.1,2.3]\times10^{-3}$.
Compared with random positions (U), ranking and redrawing values at U's
temperature (P, Appendix~\ref{app:factorial}) raises LaViDa-O CLIP-H by $2.1\ [1.4,2.9]\times10^{-3}$ and lowers Meissonic CLIP-L
by $1.9\ [0.1,3.7]\times10^{-3}$.

\begin{table}[H]
\centering\footnotesize
\caption{\textbf{Ranking minus random positions after FID calibration.}
GenEval is in percentage points, CLIP in units of $10^{-3}$.
Intervals are 95\%, except $^\ast$98.75\% and $^\dagger$97.5\%.
Dashes mark unreported comparisons. LaViDa-O uses random-position temperature $s$.
We keep both FID-selected settings fixed for GenEval. aMUSEd PickScore uses a
separate panel of 1,000 prompts with two images each.}
\label{tab:rb-beyond}\label{tab:independent}\label{tab:meisheld}
\setlength{\tabcolsep}{2.5pt}
\begin{tabular}{@{}lrrr@{}}
\toprule
Comparison & GenEval & CLIP-B & CLIP-L \\
\midrule
aMUSEd, $g=4$ & $+0.06\ [-0.84,0.96]$ & $-0.57\ [-0.85,-0.29]$ & $-0.94\ [-1.35,-0.53]$ \\
Meissonic, $g=6$ & $+0.19\ [-0.92,1.29]$ & $+0.20\ [-0.14,0.55]$ & $+0.56\ [0.14,0.99]$ \\
Meissonic, $g=3$ & --- & $+1.38\ [-0.01,2.76]$ & $+1.78\ [0.05,3.50]$ \\
MMaDA, original & --- & $+1.2\ [-0.2,2.7]^\dagger$ & $+2.1\ [0.5,3.7]^\dagger$ \\
\quad expanded menu & --- & $+0.5\ [-0.8,1.8]$ & $+1.08\ [-0.40,2.59]$ \\
\quad second panel & --- & $+1.45\ [0.27,2.64]$ & $+2.16\ [0.69,3.67]$ \\
LaViDa-O, $s=0.8$ & $-1.34\ [-3.62,1.15]$ & --- & --- \\
\midrule
\multicolumn{4}{@{}l}{PickScore \citep{pickscore}} \\
\midrule
aMUSEd, $g=4$ & $-0.043\ [-0.081,-0.006]^\ast$ &
\multicolumn{1}{l}{LaViDa-O, $s=0.8$} & $+0.014\ [-0.010,0.037]^\ast$ \\
Meissonic, $g=3$ & $+0.013\ [-0.051,0.079]^\ast$ &
\multicolumn{1}{l}{$s=0.95$, 4,900 prompts} & $-0.026\ [-0.044,-0.007]$ \\
MMaDA, original & $-0.002\ [-0.055,0.052]^\ast$ &
\multicolumn{1}{l}{$s=0.95$, 2,300 prompts} & $-0.043\ [-0.069,-0.017]$ \\
\bottomrule
\end{tabular}
\end{table}

In each of eight aMUSEd blocks, each sampler generated two images per prompt on the same
2,000 COCO captions and 553 GenEval prompts. Ranking increased within-prompt CLIP cosine distance by
$+1.75\ [0.37,3.13]\times10^{-3}$. All four prespecified one-sided
criteria held. For random positions minus ranking, the FID upper limit
fell below $+0.25$ and the lower limits exceeded $-0.001$ for CLIP-B
and $-0.01$ for both GenEval (unit scale) and diversity.
Meissonic at $g=6$ used 10,000 COCO and 4,424 GenEval images per sampler.
Its diversity gain was $+0.29\ [-1.25,1.81]\times10^{-3}$. Its GenEval interval extends past one point, and no margin was prespecified.

\subsection{Removing ranking and lowering guidance on Meissonic}
\label{app:hgeneval}\label{app:h2geneval}\label{app:h2posthoc}
Removing ranking and then lowering guidance each improved FID.
The combined GenEval loss met both prespecified criteria. It exceeded two
percentage points and its interval excluded zero (Table~\ref{tab:hgeneval}).
For removing ranking alone the interval allowed either a two-point loss
or a gain. Accuracy fell when we subsequently lowered guidance.

\begin{table}[H]
\centering\footnotesize
\caption{\textbf{Meissonic at $s=1$.} Changes give FID reductions and GenEval gains in points. We paired seeds across settings on
700 COCO prompts and separately on 553 GenEval prompts (two images each,
bootstrap stratified by task). Intervals are 95\%, except $^\ast$98.33\% for the prespecified FID comparison. The other FID contrasts are exploratory.}
\label{tab:hgeneval}
\setlength{\tabcolsep}{4pt}
\begin{tabular}{@{}lrr@{}}
\toprule
Setting & $\mathrm{FID}_{700}$ & GenEval ($\times 100$) \\
\midrule
Released ranking ($g=9$, $r=1$) & 94.98 & 49.33 \\
Random positions ($g=9$) & 81.11 & 49.76 \\
Random positions ($g=3$) & 71.05 & 46.25 \\
\midrule
Remove ranking at $g=9$ & $+13.86\ [11.58,17.40]^\ast$ & $+0.43\ [-2.34,2.87]$ \\
Lower $g$ from 9 to 3 at random positions & $+10.07\ [8.41,12.78]$ & $-3.51\ [-5.87,-1.29]$ \\
Both changes & $+23.93\ [22.61,27.55]$ & $-3.08\ [-5.74,-0.49]$ \\
\bottomrule
\end{tabular}
\end{table}

\clearpage
\subsection{Calibrating for compositional accuracy}
\label{app:lumina-geneval}

For Lumina-DiMOO \citep{xin2025lumina} we tune directly on GenEval.
At $1024\times1024$ and $w=4$ we test $s\in\{0.4,0.7,1.0,1.3\}$, including the upstream $s=1$. We fix the scoring temperature and $\tau$ at one. Random positions follow the cosine counts exactly. Ranking
ties can leave up to 18 fewer positions masked out of 4,096, so we compare
complete samplers.

We choose temperatures on 100 prompts and average two paired seeds on
each of the remaining 453, weighting all six categories equally. Within
each category we keep prompts with the same object classes together for
both splitting and paired bootstrap resampling (10,000 draws).

\begin{table}[H]
\centering\small
\caption{\textbf{Held-out GenEval scores} ($\times100$, higher is better).
The last column gives tuned ranking minus tuned random positions with
95\% intervals.}
\label{tab:lumina-geneval}
\begin{tabular}{@{}lrrrrl@{}}
\toprule
Steps & $(s_\mathrm{rank},s_\mathrm{random})$ & Upstream & Tuned ranking & Tuned random & Difference \\
\midrule
4 & $(1.3,1.0)$ & 47.82 & 47.80 & 46.61 & $+1.19\ [-1.79,4.14]$ \\
8 & $(1.3,1.3)$ & 79.20 & 78.85 & 77.12 & $+1.73\ [-1.56,5.01]$ \\
\bottomrule
\end{tabular}
\end{table}

At both step counts the best tested ranking temperature was the highest on the grid.
In the primary four-step comparison, tuning changed GenEval by
$-0.02\ [-3.03,2.92]$ points relative to upstream ranking.
Both comparisons with tuned random positions allow gains and losses.

\section{Position and value interventions}
\label{app:interventions}
\subsection{Value and position interventions at a shared temperature}
\label{app:factorial}
Within each row of Table~\ref{tab:factorial}, the four samplers share the
evaluation set and nominal commit schedule. V uses the released scoring probabilities in the finite gate
and draws from the proposal at the final step. P ranks candidates and redraws
values for selected positions. Ties and native re-masking can change the actual counts.

We designed this comparison after the MMaDA experiments in Table~\ref{tab:mmada-main}.
We regenerated all four arms on Ada using the same 700 prompts, seeds and exact
mask counts as the earlier run on Ada and Blackwell. At $s=1.4$, V recovered
96\% of the gain, versus 91\% earlier. For this comparison, MMaDA retains native re-masking
with $r=16$ for C, P and V and $r=1$ for U. We match net commit counts.

In the calibrated comparisons in Appendix~\ref{app:beyond-fid}, P redraws
at U's temperature. On LaViDa-O, final-step BF16 ties left 5,437 positions
(0.027\% of all tokens across 4,900 images) with their $s=1.6$ candidates
instead of a redraw at $s=0.95$. Some previously selected positions were
redrawn twice. In the shared-temperature comparison both draws use $s=1.6$.

If the gains from V and P were additive contributions to C's gain, their sum
would equal C's gain. The 95\% interval for the excess lies above zero
on MMaDA and LaViDa-O (Table~\ref{tab:rb-factorial}).

\begin{table}[H]
\centering\footnotesize
\caption{\textbf{Full settings, FID and contrasts for Table~\ref{tab:factorial}.}
The first panel gives FID for each sampler. In the second, gains over U are
positive when FID falls. Excess is the sum of the two intervention gains
minus the ranking gain. Intervals are paired 95\% bootstrap intervals,
resampling seeds within classes on MaskGIT. Gains use unrounded FID values.}
\label{tab:rb-factorial}
\setlength{\tabcolsep}{3.5pt}
\begin{tabular}{@{}lrlrrrr@{}}
\toprule
Model (steps) & Images & Guidance, $s$, noise & U & V & P & C \\
\midrule
aMUSEd (12) & $2{,}000\times2$ & $g=4$, 1.0, $r=6$ & 42.21 & 37.35 & 42.55 & 37.56\\
Meissonic (64) & 700 & $g=3$, 1.4, $r=3$ & 103.52 & 72.09 & 99.88 & 70.36\\
MMaDA (15) & 700 & $w=3.5$, 1.4, $r=16$ & 93.82 & 77.08 & 87.16 & 76.38\\
LaViDa-O (32) & 700 & $w=4$, 1.6, $a=3$ & 174.72 & 73.75 & 160.18 & 72.50\\
MaskGIT (4) & 50,000 & 3, 0.65, $\alpha=12$ & 12.76 & 12.26 & 12.46 & 11.98\\
MaskGIT (8) & 50,000 & 3, 1.025, $\alpha=6$ & 14.89 & 6.39 & 14.68 & 6.22\\
MaskGIT (16) & 50,000 & 3, 1.15, $\alpha=6$ & 17.76 & 5.51 & 17.70 & 5.47\\
MaskGIT (32) & 50,000 & 3, 1.125, $\alpha=12$ & 12.41 & 5.25 & 12.47 & 5.24\\
\bottomrule
\end{tabular}
\par\smallskip
\begin{tabular}{@{}lrrr@{}}
\toprule
Model (steps) & Ranking (C) & Values only (V) & Excess \\
\midrule
aMUSEd (12) & $4.65\ [3.81,5.66]$ & $4.85\ [4.09,5.74]$ & $-0.14\ [-1.35,1.03]$\\
Meissonic (64) & $33.16\ [30.75,37.14]$ & $31.42\ [28.78,35.40]$ & $1.90\ [-2.04,5.35]$\\
MMaDA (15) & $17.43\ [14.04,20.75]$ & $16.74\ [13.10,19.83]$ & $5.96\ [1.64,9.87]$\\
LaViDa-O (32) & $102.23\ [100.40,110.14]$ & $100.98\ [99.14,108.64]$ & $13.29\ [9.09,18.67]$\\
MaskGIT (4) & $0.78\ [0.61,0.94]$ & $0.49\ [0.36,0.62]$ & $0.01\ [-0.21,0.21]$\\
MaskGIT (8) & $8.67\ [8.45,8.83]$ & $8.50\ [8.29,8.64]$ & $0.04\ [-0.21,0.28]$\\
MaskGIT (16) & $12.29\ [12.05,12.46]$ & $12.26\ [12.02,12.43]$ & $0.02\ [-0.26,0.32]$\\
MaskGIT (32) & $7.17\ [6.99,7.30]$ & $7.16\ [6.97,7.30]$ & $-0.06\ [-0.28,0.17]$\\
\bottomrule
\end{tabular}
\end{table}

\subsection{Set choice with the joint value law held fixed}
\label{app:joint}
The joint law $P(X_S\mid S)$ conditions on the entire selected set $S$.
Table~\ref{tab:rb-joint} compares four samplers on LaViDa-O. A ranks in
double precision and keeps the winners. B chooses a set uniformly and
samples from A's conditional law by integrating over the lowest winning score.
C draws independently from the set-conditional marginals. D conditions only
on each position's inclusion, averaging over 4,096 competing thresholds.

We checked eight positions from each of 24 LaViDa-O states. The estimates
agreed with rejection sampling, but some differences between 128 and 256
nodes exceeded the $10^{-5}$ tolerance. We verified the 512-node results
against adaptive quadrature and checked sampling by enumerating four-position
examples. For full images, B and C used 256-point Gauss--Legendre quadrature.
The 128- and 256-point grids differed by less than $1.3\times10^{-13}$ in relative normalization
and marginal TV across 155,000 non-final steps (four positions in B, all winners in C).

A improves FID over B and raises CLIP-H by $2.1\ [0.7,3.4]\times10^{-3}$.
The FID intervals for B versus C and C versus D both include zero.
The contrasts depend on intervention order.

\begin{table}[H]
\centering\footnotesize
\caption{\textbf{Set choice with the joint value law held fixed} (LaViDa-O, $w=4$, 32 steps, $s=1.6$,
$a=3$, 2,500 prompts). Each arm runs its own trajectory with matched commit counts. Gains favor
the first arm, with 98.3\% intervals (three main contrasts) from 10,000 paired bootstrap draws.}
\label{tab:rb-joint}
\setlength{\tabcolsep}{4pt}
\renewcommand{\arraystretch}{1.05}
\begin{tabular}{@{}lll@{}}
\toprule
Arm & Positions and values & FID$_{2500}$ \\
\midrule
A & Ranked set, original candidates retained (FP64) & $37.67$ \\
B & Uniform set, same joint law & $38.76$ \\
C & Uniform set, per-position marginals given the set & $39.08$ \\
D & Uniform set, marginals given inclusion of each position & $39.17$ \\
\midrule
A$-$B & Set choice with the joint law fixed & $+1.09\ [0.17,2.07]$ \\
B$-$C & Dependence between committed values & $+0.32\ [-0.64,1.24]$ \\
C$-$D & Conditioning on the whole set & $+0.10\ [-0.79,1.02]$ \\
A$-$D & Total along this path (secondary) & $+1.50\ [0.56,2.44]$ \\
\bottomrule
\end{tabular}
\end{table}

\subsection{Sensitivity to sampling settings on MaskGIT}
\label{app:maskgit-settings}

\paragraph{Matching the noise schedule.}
For step $n=1,\ldots,T$, \citet[Appendix D.1]{demystifying} specify noise
$\alpha_{\mathrm{H}}(1-n/T)$. With our index $t=n-1$, the same schedule
uses $\alpha=\alpha_{\mathrm{H}}(T-1)/T$ in Appendix~\ref{app:maskgit}.
At four steps, the respective multipliers for $\alpha_{\mathrm{H}}=3,6,12$ are
$\alpha=2.25,4.5,9$. At $s=1$, we obtain $\mathrm{FID}_{50000}$ of
$16.46$, $20.42$ and $25.97$, respectively, compared with $14.34$, $19.17$
and $23.83$ in their Table~4. Matching the schedules leaves a difference of
$1.25$--$2.14$ FID. All sampler contrasts below use our own evaluation pipeline.

\paragraph{How much of the gain do finite-gate values recover?}
At four steps in Table~\ref{tab:rb-factorial}, the value-only sampler
recovers 63\% of ranking's gain (95\% interval $[49,81]$\%).
P gains $0.30\ [0.12,0.47]$ over U and C gains $0.29\ [0.13,0.44]$ over V.
A separate experiment compares the same
four samplers under a cosine schedule that leaves
$\lfloor256\cos(\pi n/(2T))\rfloor$ positions masked after step $n$.
We fix $s=1$ and $\alpha=4$ at both step counts and generate eight images
per class with new seeds. The arccos runs use 50 images per class and their
own calibrated ranking settings.

\begin{table}[H]
\centering\small
\caption{\textbf{MaskGIT FID at a shared temperature within each row.}
U and V choose random positions. V draws finite-gate values.
P ranks positions and redraws values from the proposal. C retains the ranked
candidates. Compare FID within rows because sample sizes differ.}
\label{tab:maskgit-settings}
\begin{tabular}{@{}lrrrrrrr@{}}
\toprule
Schedule & Steps & $s$ & $\alpha$ & U & V & P & C\\
\midrule
Arccos & 4 & 0.65 & 12 & 12.76 & 12.26 & 12.46 & 11.98\\
Cosine & 4 & 1.00 & 4 & 34.31 & 18.72 & 34.20 & 18.17\\
Arccos & 16 & 1.15 & 6 & 17.76 & 5.51 & 17.70 & 5.47\\
Cosine & 16 & 1.00 & 4 & 10.23 & 11.05 & 10.03 & 11.37\\
\bottomrule
\end{tabular}
\end{table}

With cosine counts, V recovers 97\% of the four-step gain. At 16 steps both
V and C worsen FID relative to U. The recovered fraction is specific to the
sampling settings. Temperature, ranking noise and sample size also change
between schedules, so the comparison cannot isolate the effect of the schedule.
The planned test in the cosine experiment compares the FID gain of P over U
at four steps with that at 16. The estimated difference is
$-0.09\ [-1.04,0.92]$ (95\% basic interval, 2,000 paired bootstrap draws
within classes).

\subsection{Position rules independent of candidate values}
\label{app:positions}
Halton and LPD allow a simpler comparison. Neither reads the candidate
tokens, so both the ordered sampler and the random baseline can draw
directly from the same proposal. At the released temperature, we rotate the Halton
order independently for each sample. On aMUSEd at 12 steps, Halton improves
FID over random positions by $2.10\ [1.31,2.82]$ at $g=4$ and worsens it by
$3.28\ [2.17,4.28]$ at $g=12$ (2,500 COCO prompts, three seeds per prompt,
95\% percentile intervals from 2,000 paired-prompt bootstrap draws
of the mean of the three seed-specific FID gains).
On LPD-L-256 at 20 steps, raising the guidance parameter of the released linear ramp
from 1.5 to 6.0 changes Halton's FID gain from $+1.74$ to $-0.25$ and
LPD's own gain from $-0.24$ to $+0.38$ (three seeds, 50,000 images per
setting). On Meissonic, Halton's CLIP-B gain varied across guidance levels by
0.0041 at 16 steps and 0.0028 at 32 steps. For context, the median
within-setting standard deviation across seeds was 0.012
(60 prompts from a single template, three seeds).
These tests leave open how the orders compare after separate calibration.

\end{document}